%% file: main.tex
\documentclass[10pt,twocolumn,letterpaper]{article}
\usepackage[pagenumbers]{cvpr}
\input{preamble}
\input{paper_info}

\begin{document}
\maketitle
\input{sec/0_abstract}
\input{sec/1_intro}
\input{sec/2_related_work}
\input{sec/3_method}
\input{sec/4_experiments}
\input{sec/5_conclusion}

\section*{LLM Usage Statement}
We used LLM-based assistants (ChatGPT by OpenAI and Claude by Anthropic) as follows.
(i) \emph{Writing:} the authors drafted the manuscript in their native language; LLMs were used to translate it into English and to edit grammar, wording and concision.
(ii) \emph{References:} LLMs were used to check bibliographic metadata (venue, year) of cited works; every reference was verified by the authors against its original source.
(iii) \emph{Figures:} LLMs were used to suggest ideas for the visual design of the method diagrams (e.g., layout and how to depict each component); the authors created all figures themselves, and no data plots or reported results were generated by LLMs.
(iv) \emph{Code:} LLM coding assistants were used for parts of the implementation and evaluation scripts; all code was reviewed and run by the authors, and all reported numbers come from these runs.
The research questions, method design, experimental protocol, and analysis of results are the authors' own.
The frozen OpenVLA-7B backbone, a pretrained model used as the vision-language encoder, is a component of the method rather than a research or writing assistant.
The authors take full responsibility for all content of this paper.

{
\small
\bibliographystyle{ieeenat_fullname}
\bibliography{main}
}
\clearpage
\setcounter{figure}{0}
\setcounter{table}{0}
\setcounter{equation}{0}
\setcounter{algorithm}{0}
\renewcommand{\theHfigure}{appendix.\arabic{figure}}
\renewcommand{\theHtable}{appendix.\arabic{table}}
\renewcommand{\theHequation}{appendix.\arabic{equation}}
\providecommand{\theHalgorithm}{\arabic{algorithm}}
\renewcommand{\theHalgorithm}{appendix.\arabic{algorithm}}
\raggedbottom
\maketitlesupplementary
\input{sec/supplementary_body_formal}
\end{document}

%% file: preamble.tex
\usepackage{algorithm}
\usepackage{algorithmic}
\usepackage{float}    
\usepackage{placeins} 
\definecolor{cvprblue}{rgb}{0.21,0.49,0.74}
\usepackage[pagebackref,breaklinks,colorlinks,allcolors=cvprblue]{hyperref}
\ifdefined\pdfsuppressptexinfo
\fi

%% file: paper_info.tex
\title{W-MoE: Predictive World-Model-Grounded Routing for Residual Flow Skill Experts}
\author{%
\begin{minipage}{0.96\textwidth}
\centering\normalsize
Xintao Chao\textsuperscript{1,*}, Yushan Liu\textsuperscript{1,*}, Yanrui Xu\textsuperscript{2}, Hongsheng Li\textsuperscript{1}, Lingfeng Zhang\textsuperscript{1}\\
Yifan Xie\textsuperscript{1}, Shoujie Li\textsuperscript{4}, Shiyuan Dong\textsuperscript{3}, Peibo Sun\textsuperscript{3}, Fang Chen\textsuperscript{3}, Wenbo Ding\textsuperscript{1,\textdagger}\\[0.5em]
\small
\textsuperscript{1}Tsinghua University\\
\textsuperscript{2}Huazhong University of Science and Technology\\
\textsuperscript{3}Shanghai Jiao Tong University\\
\textsuperscript{4}Nanyang Technological University\\[0.4em]
\textsuperscript{*}Equal contribution.\quad
\textsuperscript{\textdagger}Corresponding author.
\end{minipage}%
}
\hypersetup{
  pdftitle={W-MoE: Predictive World-Model-Grounded Routing for Residual Flow Skill Experts},
  pdfauthor={Xintao Chao, Yushan Liu, Yanrui Xu, Hongsheng Li, Lingfeng Zhang, Yifan Xie, Shoujie Li, Shiyuan Dong, Peibo Sun, Fang Chen, Wenbo Ding},
  pdfsubject={Robotics; vision-language-action policies},
  pdfkeywords={robot manipulation, world model, mixture of experts, action chunking}
}

%% file: sec/0_abstract.tex
\begin{abstract}
Action chunking amortizes inference in vision-language-action policies, but during long-horizon manipulation a single chunk can span several skills.
A policy must therefore decide which positions within a chunk need correction and how much of the chunk to execute before replanning.
We introduce W-MoE (World-Model-Grounded Mixture of Experts), which makes both decisions from the predicted consequences of a shared nominal plan.
A World Model predicts the multi-horizon latent consequences of a 16-step nominal plan, and a Temporal Router uses them to assign one of six residual flow experts, or no correction, to each action position.
Risk-Gated Execution then commits a nonempty prefix based on route uncertainty, motion discontinuity, and residual magnitude, and the policy replans from the latest observation.
Averaged over three training seeds, W-MoE achieves 98.0\% success on LIBERO and 82.1\% full-sequence success (SR@5) with an average completed length of 4.58/5 on CALVIN ABC$\rightarrow$D.
Shuffling the predicted future tokens at inference reduces both the agreement between predicted expert transitions and skill boundaries and task success, indicating that the Temporal Router relies on the temporal structure of the predictions.
On four real-world single-arm tasks, W-MoE reaches 62.5\% mean success, compared with 43.8\% for OpenVLA-OFT.
These results suggest that predicted consequences localize where control should change within a chunk, while route-and-motion diagnostics decide how far to commit.
\end{abstract}

%% file: sec/1_intro.tex
\begin{figure}[t]
    \centering
    \includegraphics[width=\columnwidth]{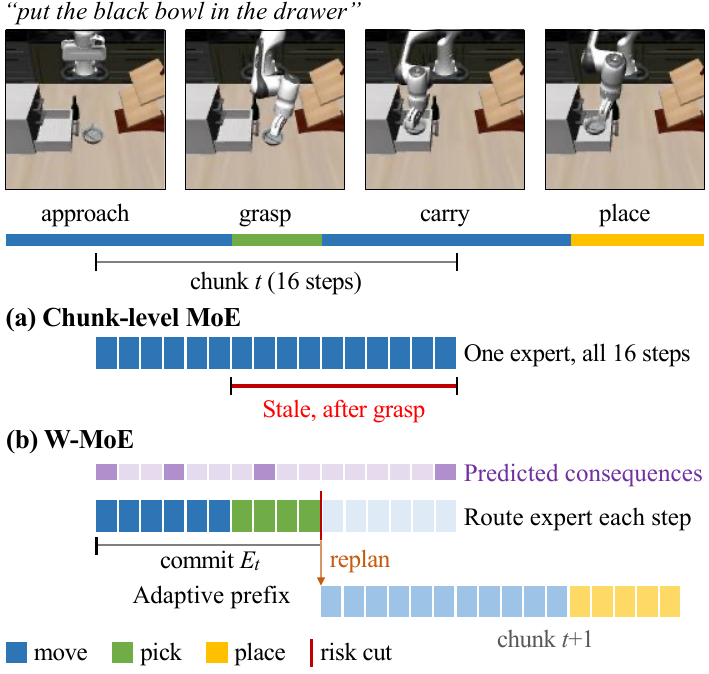}
    \caption{\textbf{Chunk-level MoE versus W-MoE.} (a)~Chunk-level MoE selects one expert from VLM features for all 16 steps of a chunk, so actions after the grasp still follow the pre-grasp expert. (b)~W-MoE routes each position from the World Model's predicted consequences of a shared nominal plan, so different residual experts refine different steps of the same chunk; Risk-Gated Execution then commits a prefix of length~$E_t$ and replans.}
    \label{fig:concept}
\end{figure}
\section{Introduction}

Action chunking predicts several continuous actions per inference call, which improves local motion consistency and amortizes inference cost~\cite{zhao2023act,chi2023diffusionpolicy,kim2025openvlaoft,black2024pi0}. Long-horizon tasks, however, move through distinct control modes such as approach, grasp, transport, placement, and interaction. When a chunk crosses one of these skill boundaries, its later actions may rely on assumptions that grasping, release, or contact has already invalidated. A long-horizon policy must therefore decide both where within a chunk the control mode should change and how much of the chunk to execute.

Observations and interaction histories describe the current and past states of a task, whereas a nominal plan and its predicted consequences describe what may happen next. Chunked VLA and flow-based policies generate each chunk as a single sequence without a position-wise skill schedule. Future-aware policies use predictions to generate actions, condition the policy, evaluate plans, or refine them iteratively~\cite{koo2026hamlet,jing2026moh,nguyen2026foca,guo2026vlaw}, whereas mixture-of-experts and skill-structured policies route experts from language, observations, tokens, or chunk-level features~\cite{deng2026smodp,liu2026legato}. It remains unclear whether the predicted consequences of a plan can indicate where within that plan control should change, and whether the same signal can decide how much of the plan to commit. We therefore treat each nominal plan as a predicted trajectory: its predicted consequences select a residual correction for each position, and the resulting route and motion diagnostics set how far the plan is committed~(Fig.~\ref{fig:concept}).

\begin{figure*}[!t]
    \centering
    \includegraphics[width=0.90\textwidth]{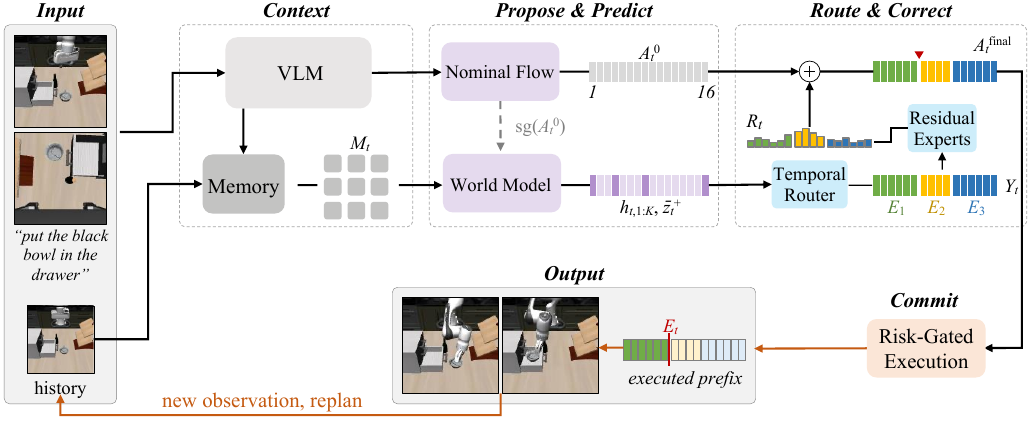}
    \caption{\textbf{Overview of W-MoE.} \emph{Context:} a frozen VLM Backbone encodes the primary and wrist views and the instruction, and the Memory Module summarizes the in-episode history into memory tokens~$M_t$. \emph{Propose \& Predict:} Nominal Flow proposes a shared 16-step chunk~$A_t^0$, and the World Model predicts its latent consequences from $M_t$ and $\operatorname{sg}(A_t^0)$, returning world tokens~$h_{t,1:K}$ and a pooled summary~$\bar z_t^{+}$. \emph{Route \& Correct:} the Temporal Router assigns each position one residual expert or the zero-residual route by Hard Top-1 routing ($Y_t$), and the selected residuals~$R_t$ are added to $A_t^0$ to form $A_t^{\mathrm{final}}$. \emph{Commit:} Risk-Gated Execution executes a prefix of length~$E_t$, discards the remainder, and replans from the new observation.}
    \label{fig:overview}
\end{figure*}

We instantiate this idea in \textbf{W-MoE} (\textbf{W}orld-\textbf{M}odel-Grounded Mixture \textbf{o}f \textbf{E}xperts), shown in Fig.~\ref{fig:overview}. A frozen VLM Backbone and a lightweight Memory Module provide the policy context. Nominal Flow proposes a shared 16-step nominal plan, and the World Model predicts its latent consequences at multiple horizons. The Temporal Router maps the resulting position-wise world tokens to a hard route schedule over six residual flow experts and a parameter-free zero-residual route. Risk-Gated Execution then commits a nonempty prefix according to route uncertainty, motion discontinuity, and residual magnitude, after which W-MoE replans from the latest observation.

We evaluate W-MoE on standard LIBERO, on the official 1,000-sequence CALVIN ABC$\rightarrow$D protocol, and on four real-world single-arm tasks. Cumulative ablations measure the incremental effects of skill experts, position-wise routing, future grounding, and Risk-Gated Execution. Controlled interventions on the World Model input and the world tokens further test whether the Temporal Router uses predicted temporal structure rather than current-state information alone. Averaged over three training seeds, W-MoE achieves 98.0\% success on LIBERO and 82.1\% SR@5 with an average completed length of 4.58 on CALVIN ABC$\rightarrow$D. The real-world tasks span repeated collection, sustained contact, articulated-object manipulation, and sequential precision placement (Sec.~\ref{sec:real_world}). On these tasks, W-MoE reaches 62.5\% mean success, compared with 43.8\% for OpenVLA-OFT under matched demonstrations and layouts.

Our contributions are threefold:
\begin{itemize}
    \item We introduce \textbf{W-MoE}, a predictive chunk-control framework that uses the latent consequences of a shared nominal plan to decide both where to apply position-wise residual corrections and how much of the plan to commit.

    \item We realize the routing decision with a consequence-conditioned Hard Top-1 Temporal Router over a Shared Residual Flow Trunk with six verb-seeded expert heads, and the commitment decision with Risk-Gated Execution.

    \item On LIBERO, CALVIN ABC$\rightarrow$D, and four real-world single-arm tasks, we show that future grounding and Risk-Gated Execution raise CALVIN SR@5 from 70.8\% to 77.9\% and 82.1\%, and that shuffling the predicted world tokens lowers LIBERO-Long success from 98.0\% to 88.4\%, indicating that the Temporal Router relies on the temporal structure of the predictions.
\end{itemize}

%% file: sec/2_related_work.tex
\section{Related Work}

\noindent\textbf{Vision-Language-Action Policies and Chunked Action Generation.}
Demonstration interfaces support skill learning through visual and haptic feedback~\cite{chao2025exo} and active viewpoint and focal-length control~\cite{liu2025avractivevisiondrivenrobotic}. VLA policies map vision and language to robot actions~\cite{team2024octo,kim2024openvla,intelligence2025pi05,liu2026pactwam}, and action chunking is widely used to improve short-horizon coherence while amortizing inference~\cite{zhao2023act,chi2023diffusionpolicy,black2024pi0,kim2025openvlaoft}. Recent work further strengthens long-horizon execution through history conditioning, horizon adaptation, motion-aware representations, or cross-chunk continuation~\cite{fan2025long,koo2026hamlet,jing2026moh,black2025real,lin2026hif,liu2026legato}. These advances improve dense action generation, but the chunk is still treated as a unified sequence rather than a position-wise skill schedule. W-MoE retains a flow-based nominal chunk and derives residual expert routes and an execution prefix from that plan's predicted consequences.

\noindent\textbf{World Models and Future-Aware Robot Policies.}
World models predict environment evolution for planning or policy learning, spanning video planning, latent dynamics, and interactive simulation~\cite{liu2026oawamobjectaddressableworldaction, zhou2024robodreamer,zhu2025irasim,zhu2026astra,assran2025vjepa2}. Recent VLA systems use future representations for latent alignment, policy--world-model co-training, adaptation, progress guidance, memory-based replanning, or test-time imagination ablations~\cite{zheng2025flare,sun2026vla,guo2026vlaw,yuan2026fastwam,yan2026progressvla}. Unlike these uses of predicted futures, W-MoE converts the position-wise world tokens predicted for one shared nominal plan into sparse residual routing.

\noindent\textbf{Skill-Specialized Mixture of Experts and Adaptive Closed-Loop Execution.}
Skill-structured and MoE policies specialize experts by task, embodiment, force, semantics, or hierarchical routing~\cite{shen2025action,zhang2025language,li2026semanticvla,du2025himoe,shao2026symskill,hao2026smp,zhang2026atomicvla,hu2026behavioral,deng2026smodp}. PerceptDrive applies scene-conditioned expert routing to world-action modeling for autonomous driving~\cite{liu2026perceptdrive}. Expert choice is usually made from language, observations, or chunk-level features, which cannot represent skill changes within a chunk. CheckVLA uses an action-conditioned world model to verify ongoing execution and trigger suffix repair~\cite{liu2026checkvla}. W-MoE seeds six residual flow experts with training-time verb labels and routes them at deployment with Hard Top-1 decisions derived from nominal-plan consequences. The same route schedule then drives Risk-Gated Execution before synchronous replanning.

%% file: sec/3_method.tex
\section{Method}
\label{sec:method}

\subsection{Task and Output Definition}

At environment step \(t\), the policy receives the current primary-view observation \(I_t^p\), wrist-view observation \(I_t^w\), task instruction \(\ell\), and the in-episode visual--action history \(\mathcal{H}_t\):
\begin{equation}
X_t=\left(I_t^p,I_t^w,\mathcal{H}_t,\ell\right).
\end{equation}
The history \(\mathcal{H}_t\) contains only observations and executed actions from the current episode before step \(t\). Future observations, unexecuted action suffixes, training targets, skill labels, and previous episodes are excluded. The Memory Module is cleared at every environment reset.

Given \(X_t\), W-MoE predicts a nominal action chunk
\begin{equation}
A_t^0=\{a_{t,j}^0\}_{j=1}^{K},\qquad K=16,
\end{equation}
where \(a_{t,j}^0=(m_{t,j}^0,g_{t,j}^0)\) contains a normalized six-dimensional relative motion \(m_{t,j}^0\in\mathbb{R}^6\) and a gripper probability \(g_{t,j}^0\in[0,1]\). The model also predicts latent consequences \(Z_t^+\), position-wise routes \(Y_t=\{y_{t,j}\}_{j=1}^{K}\), and motion residuals \(R_t=\{r_{t,j}\}_{j=1}^{K}\). Each route satisfies
\begin{equation}
y_{t,j}\in\mathcal{Y}=\{1,\ldots,6,\varnothing\},
\end{equation}
where the first six choices correspond to learnable residual flow experts and \(\varnothing\) denotes the parameter-free zero-residual route.

The experts modify only the continuous motion dimensions. The candidate action at position \(j\) is
\begin{equation}
a_{t,j}^{\mathrm{final}}=
\left(
\operatorname{clip}\!\left(m_{t,j}^0+r_{t,j},-1,1\right),
\mathbb{I}\!\left[g_{t,j}^0\geq0.5\right]
\right).
\end{equation}
These actions form the candidate chunk \(A_t^{\mathrm{final}}=\{a_{t,j}^{\mathrm{final}}\}_{j=1}^{K}\), of which W-MoE commits only a selected prefix:
\begin{equation}
A_t^{\mathrm{exec}}
=\{a_{t,j}^{\mathrm{final}}\}_{j=1}^{E_t},
\qquad
1\leq E_t\leq K=16.
\end{equation}
The policy always executes a nonempty prefix, records only the executed actions, discards the remaining suffix, and replans synchronously from the latest observation. The decision interface is
\begin{equation}
X_t\mapsto
(A_t^0,Z_t^+,h_{t,1:K},Y_t,R_t,E_t)
\mapsto A_t^{\mathrm{exec}}.
\end{equation}

\subsection{W-MoE Overview}

Fig.~\ref{fig:overview} summarizes how W-MoE predicts the consequences of a shared nominal plan and uses them to select position-wise residual corrections and an execution prefix.

\noindent\textbf{Context encoding and memory formation.}
A frozen VLM Backbone encodes the two observations and task instruction into language context \(c_t^{\mathrm{lang}}\) and policy context \(c_t^{\mathrm{pol}}\). A lightweight Memory Module forms \(M_t\) from the latest eight visual--action positions and four sparsely selected positions from the earlier episode prefix.

\noindent\textbf{Nominal Flow.}
Nominal Flow proposes a shared nominal plan that serves as the action reference for all residual experts:
\begin{equation}
A_t^0\sim p_{\theta}(A_t^0\mid c_t^{\mathrm{pol}}).
\end{equation}

\noindent\textbf{World Model.}
The World Model predicts the latent consequences of \(A_t^0\) from the memory tokens:
\begin{equation}
\left(Z_t^+,h_{t,1:K}\right)\sim
p_{\phi}\!\left(
Z_t^+,h_{t,1:K}
\mid M_t,\operatorname{sg}(A_t^0)
\right),
\end{equation}
where \(\operatorname{sg}(\cdot)\) blocks gradients through the nominal action. The latent consequences collect future and delta latents at each prediction horizon \(\delta\):
\begin{equation}
Z_t^+=\{\hat z_{t,\delta},\,\Delta\hat z_{t,\delta}\}_{\delta\in\mathcal{D}_{\mathrm{fut}}},\qquad
\mathcal{D}_{\mathrm{fut}}=\{1,4,8,16\}.
\end{equation}
The World Model also returns world tokens \(h_{t,1:K}\) and a pooled summary \(\bar z_t^+\). Prediction stays in latent space and is conditioned on the shared nominal plan alone, so one prediction serves all six experts; no future RGB frames or expert-specific rollouts are generated.

\subsection{World-Model-Grounded Residual MoE Action Policy}

\noindent\textbf{Future-grounded temporal routing.}
A 16-step chunk may span several motor skills, so the Temporal Router assigns an expert to each position, conditioning on the world tokens \(h_{t,j}\) and pooled summary \(\bar z_t^+\) predicted for \(A_t^0\). The query at position \(j\) is
\begin{equation}
q_{t,j}
=
\operatorname{Emb}_a(a_{t,j}^0)
+
W_h(h_{t,j})
+
e_j,
\end{equation}
where \(\operatorname{Emb}_a\) embeds the nominal action, \(W_h\) projects the world token, and \(e_j\) is a learned position embedding. The route distribution is
\begin{equation}
\pi_{t,j}
=
\operatorname{softmax}\!\left(
f_{\psi}(q_{t,j},\bar z_t^+)
\right).
\end{equation}
Deployment applies deterministic Hard Top-1 routing:
\begin{equation}
y_{t,j}
=
\arg\max_{k\in\mathcal{Y}}
\pi_{t,j,k}.
\end{equation}
Besides the nominal action, the Temporal Router observes the scene only through \(h_{t,j}\) and \(\bar z_t^+\); routing is therefore \emph{world-model-grounded}.

\noindent\textbf{Shared residual flow trunk and position-wise expert correction.}
The six experts share the Shared Residual Flow Trunk, flow-time representation, noise process, and solver. At flow time \(s\in[0,1]\), lightweight expert head \(H_k\) maps trunk feature \(u_{t,j}(s)\) to a velocity:
\begin{equation}
v_{t,j}^{(k)}(s)=H_k(u_{t,j}(s)),
\qquad k\in\{1,\ldots,6\}.
\end{equation}
With one-hot gate \(\gamma_{t,j,k}\), the routed velocity is
\begin{equation}
v_{t,j}^{\mathrm{res}}(s)
=
\sum_{k=1}^{6}\gamma_{t,j,k}v_{t,j}^{(k)}(s).
\end{equation}
One shared residual-flow solve integrates this field with routes fixed across solver steps. The motion residual \(r_{t,j}\) is the norm-projected endpoint at \(s=1\) (see the supplementary material).

For the zero-residual route,
\begin{equation}
y_{t,j}=\varnothing
\quad\Longrightarrow\quad
r_{t,j}=0.
\end{equation}
The parameter-free zero-residual route is a bypass, valid only at non-padded positions, that preserves the nominal motion and the independently predicted gripper output. Padding has no route target, is masked from routing and expert losses, and is never executed. Residual projection, magnitude regularization, and action clipping constrain each expert to make local corrections.

\begin{figure*}[t]
    \centering
    \includegraphics[width=0.85\textwidth]{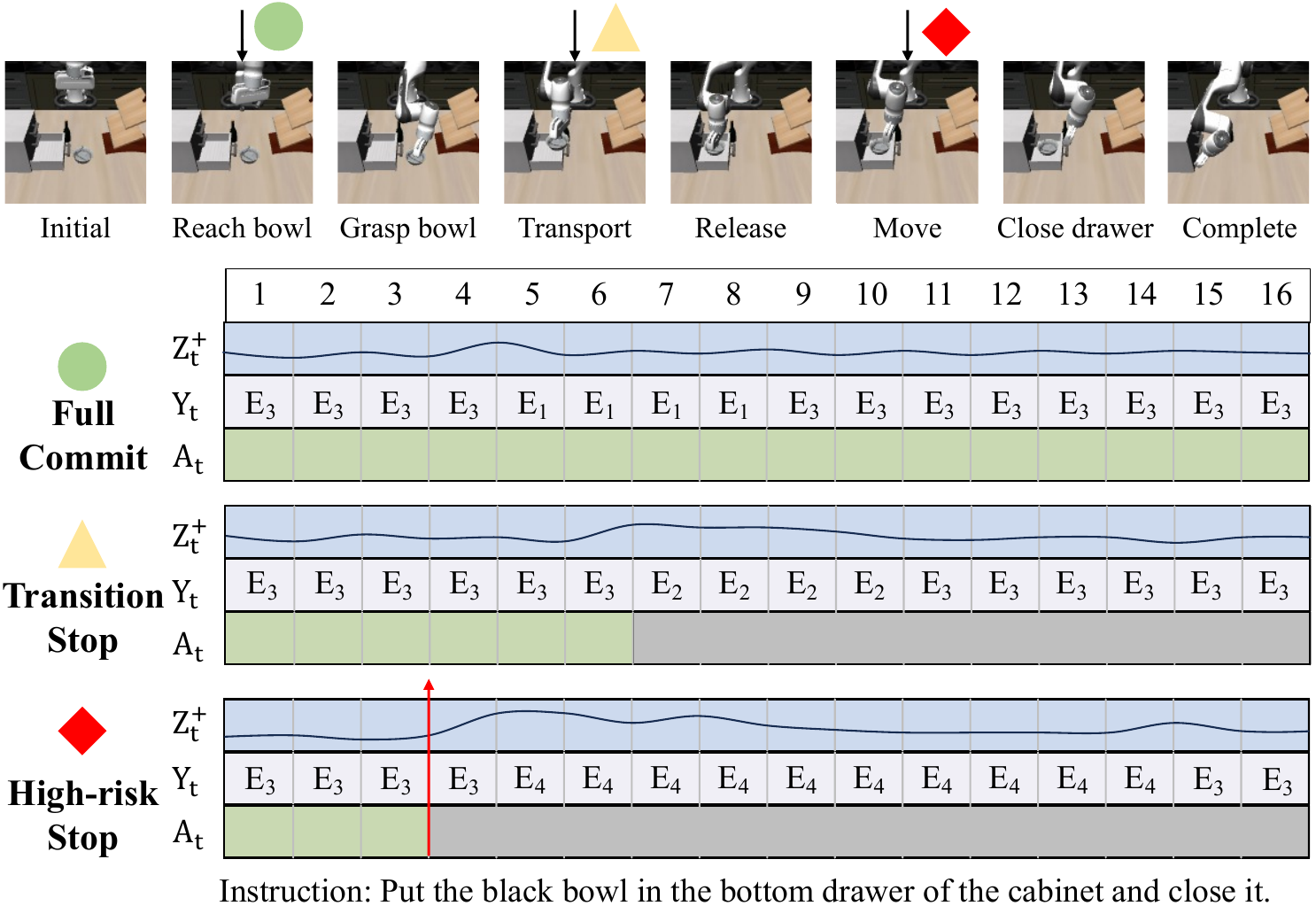}
    \caption{\textbf{Risk-Gated Execution on a 16-step candidate chunk.} For each regime, rows show the predicted consequences~$Z_t^{+}$, the route schedule~$Y_t$, and committed (green) versus discarded (gray) positions; markers link each regime to its keyframe in the LIBERO-Long episode above. \emph{Full Commit:} no blocking event, so all 16 positions are executed. \emph{Transition Stop:} execution stops before a medium-risk expert transition. \emph{High-risk Stop:} execution stops before a high-risk position (red arrow), even without a route change. $E_1$--$E_4$ denote the pick, place, move, and open/close experts. Schedules, risk states, and masks are schematic.}
    \label{fig:execution}
\end{figure*}

\noindent\textbf{Risk-Gated Execution.}
The route sequence also determines the committed prefix (Fig.~\ref{fig:execution}).
W-MoE evaluates four position-wise signals (route entropy, top-2 margin, adjacent motion jump, and residual norm) from \(\pi_{t,j}\), \(m_{t,j}^0\), and \(r_{t,j}\); their closed forms and thresholds are reported in the supplementary material.
Medium-risk tests apply only at expert transitions (\(y_{t,j}\neq y_{t,j-1}\)), whereas high-risk tests apply at every position.
Let \(\chi_t^{\mathrm{mid}}(j)\) and \(\chi_t^{\mathrm{hi}}(j)\) denote the corresponding threshold tests.
\noindent
The blocking position and committed length are
\begin{align}
\mathcal{B}_t^{\mathrm{mid}}
&=
\{j\geq 2 : y_{t,j}\neq y_{t,j-1},\;\chi_t^{\mathrm{mid}}(j)=1\},\\
\mathcal{B}_t^{\mathrm{hi}}
&=
\{j : \chi_t^{\mathrm{hi}}(j)=1\},\\
b_t
&=
\min\!\left(
\mathcal{B}_t^{\mathrm{mid}}
\cup
\mathcal{B}_t^{\mathrm{hi}}
\cup
\{K+1\}
\right),\\
E_t
&=
\begin{cases}
K, & b_t=K+1,\\
\max(1,\,b_t-1), & b_t\leq K.
\end{cases}
\end{align}
Low-risk transitions remain executable. If the earliest blocking position is \(b_t{=}1\), the policy still commits \(E_t{=}1\) and replans immediately, so every planning cycle advances by at least one environment step.
The gate is a hand-designed rule whose thresholds are fixed before benchmark evaluation.

\subsection{Staged Learning and Training Objectives}

W-MoE uses three training stages for nominal action generation, expert specialization, and predicted routing.

\noindent\textbf{Stage 1: context, Nominal Flow, and World Model pretraining.}
The VLM Backbone and visual teacher are frozen. We train the Memory Module, Nominal Flow, gripper head, and World Model. Conditional flow matching supervises six-dimensional motion, and binary cross-entropy supervises the gripper. Future and delta latents are aligned with frozen visual targets. The action condition gradually changes from demonstration actions to Nominal Flow samples. The World Model loss is downweighted when a sample deviates from demonstration motion; the supplementary material specifies both schedules.

\noindent\textbf{Stage 2: verb-seeded residual expert warm-start.}
Each valid position receives a training-time verb label mapped to one of six motor skills or to zero-residual, forming \(Y_t^\star\).
Dataset-specific leading-verb mappings construct these labels under a shared seven-route taxonomy; the mappings and label statistics are reported in the supplementary material.
Oracle position-wise routing trains the selected expert toward
\begin{equation}
r_{t,j}^{\star}
=
m_{t,j}^{\star}
-
\operatorname{sg}(m_{t,j}^{0}),
\end{equation}
where \(m_{t,j}^{\star}\) is the demonstration motion. Masked route cross-entropy initializes the Temporal Router. Unknown and padded positions are ignored. Positions labeled zero-residual retain zero residual and produce no expert loss. Nominal Flow and the gripper head remain frozen.

\noindent\textbf{Stage 3: joint fine-tuning with predicted routing.}
Straight-through Gumbel-Softmax gradually replaces oracle routes. The forward pass uses hard one-hot assignments, while gradients pass through soft probabilities. The World Model, Temporal Router, Shared Residual Flow Trunk, and expert heads are jointly fine-tuned at lower learning rates. The VLM Backbone remains frozen. At deployment, deterministic Hard Top-1 routing replaces Gumbel sampling. The visual teacher, verb labels, and oracle routes serve only as training supervision.

The complete objective is
\begin{equation}
\begin{aligned}
\mathcal{L}
={}&
\lambda_{\mathrm{nom}}\mathcal{L}_{\mathrm{nom}}
+\lambda_{\mathrm{grip}}\mathcal{L}_{\mathrm{grip}}
+\lambda_{\mathrm{future}}\mathcal{L}_{\mathrm{future}}
+\lambda_{\Delta}\mathcal{L}_{\Delta} \\
&+
\lambda_{\mathrm{route}}\mathcal{L}_{\mathrm{route}}
+\lambda_{\mathrm{res}}\mathcal{L}_{\mathrm{res}}
+\lambda_{\mathrm{bal}}\mathcal{L}_{\mathrm{bal}}
+\lambda_{\mathrm{reg}}\mathcal{L}_{\mathrm{reg}}.
\end{aligned}
\end{equation}
The nominal and gripper terms supervise action generation; the future and delta terms supervise latent consequences. The route and residual terms supervise expert assignment and correction. The balance loss discourages unused routes, and \(\mathcal{L}_{\mathrm{reg}}\) limits residual magnitude. Stage-inactive terms use zero weights or frozen modules.

%% file: sec/4_experiments.tex
\section{Experiments}

We evaluate standard manipulation and long-horizon sequential performance on LIBERO and CALVIN ABC$\rightarrow$D. Cumulative component ablations and controlled action-conditioning and future-signal interventions isolate the contributions of routing and execution. Section~\ref{sec:real_world} complements these benchmarks with deployment on four single-arm real-world tasks.

\subsection{Experimental Setup}

\paragraph{Benchmarks and metrics.}
LIBERO~\cite{liu2023libero} evaluates 50 official initial states for each of 10 tasks in the Spatial, Object, Goal, and Long suites. This yields 2,000 episodes per checkpoint; success uses the official completion signal, and we report the equal-weight suite average. CALVIN~\cite{mees2022calvin} follows the official ABC$\rightarrow$D protocol, in which policies trained on environments A--C are tested on 1,000 five-task sequences in unseen environment D. We report $\mathrm{SR@}k$, the fraction completing at least $k$ consecutive subtasks, and the average completed length, the mean number of consecutive subtasks completed.

\paragraph{Training setup.}
We initialize the frozen VLM Backbone from the public OpenVLA-7B checkpoint and use a frozen DINOv2-S encoder only to construct training-time future visual targets. For the simulation benchmarks, benchmark-specific models are trained on the four official LIBERO no-noop suites or the official CALVIN ABC RLDS split, without additional robot trajectories. CALVIN environment D is excluded from training, normalization, model selection, and hyperparameter tuning. Optimization uses AdamW in BF16 on eight NVIDIA A800 80GB GPUs. For each simulation benchmark and analyzed variant, we train three seeds and report the mean of their Stage-3 validation-best checkpoints; standard deviations are reported in the supplementary material. The real-world protocol uses a separate single-arm demonstration dataset and independently selected checkpoints, as detailed in the supplementary material.
Full implementation, training, checkpoint-lineage, and baseline-provenance details are reported in the supplementary material; additional controlled studies and expert-specialization diagnostics are reported in the supplementary material.

\begin{table}[!t]
    \centering
    \caption{\textbf{Success rates (\%) on the four LIBERO suites.} Avg.\ is the unweighted mean over suites. W-MoE: mean over three training seeds; baselines: values reported in the cited papers. Bold marks the best result in each column.}
    \label{tab:libero_small}
    \small
    \setlength{\tabcolsep}{4pt}
    \begin{tabular*}{\columnwidth}{@{\extracolsep{\fill}}lccccc@{}}
    \toprule
    Method & Spatial & Object & Goal & Long & Avg. \\
    \midrule
    OpenVLA~\cite{kim2024openvla} & 84.7 & 88.4 & 79.2 & 53.7 & 76.5 \\
    WorldVLA~\cite{cen2025worldvla} & 85.6 & 89.0 & 82.6 & 59.0 & 79.1 \\
    $\pi_0$~\cite{black2024pi0} & 96.8 & 98.8 & 95.8 & 85.2 & 94.2 \\
    MemoryVLA~\cite{shi2025memoryvla} & 98.4 & 98.4 & 96.4 & 93.4 & 96.7 \\
    VITA~\cite{ma2025vita} & 95.9 & 98.9 & 95.1 & 96.8 & 96.7 \\
    OpenVLA-OFT~\cite{kim2025openvlaoft} & 97.7 & 98.0 & 96.1 & 95.3 & 96.8 \\
    $\pi_{0.5}$~\cite{intelligence2025pi05} & 98.8 & 98.2 & \textbf{98.0} & 92.4 & 96.9 \\
    VLA-JEPA~\cite{sun2026vla} & 96.2 & \textbf{99.6} & 97.2 & 95.8 & 97.2 \\
    \midrule
    \textbf{W-MoE (ours)} & \textbf{99.3} & 97.2 & 97.6 & \textbf{98.0} & \textbf{98.0} \\
    \bottomrule
    \end{tabular*}
\end{table}

\begin{figure}[!t]
    \centering
    \includegraphics[width=\columnwidth]{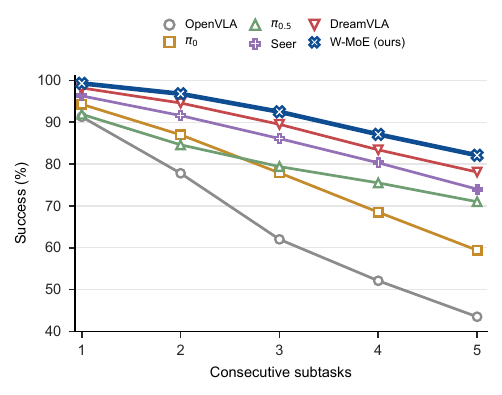}
    \caption{\textbf{CALVIN ABC$\rightarrow$D success versus number of consecutive subtasks.} SR@$k$ is the fraction of the 1{,}000 official sequences that complete at least $k$ consecutive subtasks. W-MoE is the mean over three training seeds; baseline curves use values reported in the cited papers for a subset of the methods in Table~\ref{tab:calvin}.}
    \label{fig:calvin_curve}
\end{figure}

\begin{table}[!t]
    \centering
    \caption{\textbf{Results on CALVIN ABC$\rightarrow$D.} SR@5 is in \%; Avg.\ Len.\ is the average number of consecutive subtasks completed (0--5). W-MoE: mean over three training seeds; baselines: values reported in the cited papers.}
    \label{tab:calvin}
    \small
    \setlength{\tabcolsep}{2.5pt}
    \begin{tabular}{@{}lcc@{}}
    \toprule
    Method & SR@5 & Avg.\ Len. \\
    \midrule
    OpenVLA~\cite{kim2024openvla} & 43.5 & 3.27 \\
    $\pi_0$~\cite{black2024pi0} & 59.4 & 3.87 \\
    MoDE~\cite{reuss2024moe} & 63.5 & 4.01 \\
    $\pi_{0.5}$~\cite{intelligence2025pi05} & 71.0 & 4.02 \\
    AtomicVLA~\cite{zhang2026atomicvla} & 69.1 & 4.09 \\
    OpenVLA-OFT~\cite{kim2025openvlaoft} & 72.9 & 4.28 \\
    Seer~\cite{tian2024seer} & 74.0 & 4.28 \\
    VPP~\cite{hu2024vpp} & 76.9 & 4.33 \\
    DreamVLA~\cite{zhang2025dreamvla} & 78.1 & 4.44 \\
    \midrule
    \textbf{W-MoE (ours)} & \textbf{82.1} & \textbf{4.58} \\
    \bottomrule
    \end{tabular}
\end{table}

\paragraph{Comparison protocol and analyzed variants.}
Tables~\ref{tab:libero_small} and~\ref{tab:calvin} compare W-MoE with results reported under each method's own pretraining and fine-tuning recipe. Tables~\ref{tab:component_ablation} and~\ref{tab:future_routing} provide controlled component-level attribution. All W-MoE evaluations use benchmark-specific checkpoints and action statistics under deterministic deployment routing and the official evaluation protocols.

\subsection{Main Results}

\paragraph{Standard manipulation performance.}
W-MoE achieves a 98.0\% average success rate across the four LIBERO suites and the same rate on LIBERO-Long (Table~\ref{tab:libero_small}). The largest margin is on LIBERO-Long, where the strongest listed baseline, VITA, reports 96.8\%; the average exceeds the best listed value, 97.2\% for VLA-JEPA, by 0.8 points. W-MoE also leads on Spatial (99.3\%), while VLA-JEPA reports higher Object success (99.6\% vs.\ 97.2\%) and $\pi_{0.5}$ reports higher Goal success (98.0\% vs.\ 97.6\%).

\paragraph{Long-horizon sequential performance.}
Under the official CALVIN evaluation, in which a task oracle determines subtask success, W-MoE achieves an average completed length of 4.58 and an SR@5 of 82.1\% (Table~\ref{tab:calvin}). Relative to DreamVLA, the strongest listed method, SR@5 increases by 4.0 points and the average completed length by 0.14. The margin over DreamVLA widens with sequence length, from 1.1 points at SR@1 to 4.0 points at SR@5 (Fig.~\ref{fig:calvin_curve}).

\setcounter{dbltopnumber}{1}
\begin{figure*}[t]
    \centering
    \includegraphics[width=\textwidth,trim=0bp 32bp 0bp 44bp,clip]{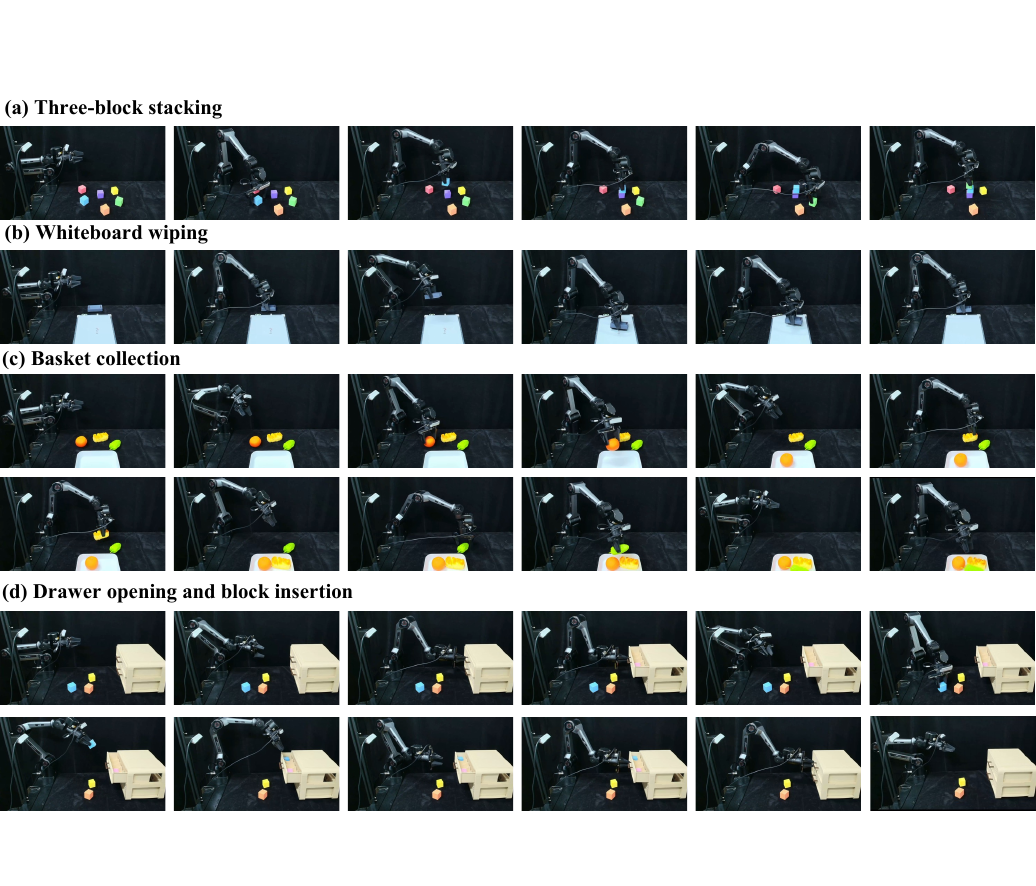}
    \caption{\textbf{Real-world tasks on a single PiperX arm.} Keyframes from W-MoE rollouts of (a)~three-block stacking, (b)~whiteboard wiping, (c)~basket collection, and (d)~drawer opening and block insertion. Frames run left to right; (c) and (d) continue on a second row.}
    \label{fig:real_world_tasks}
\end{figure*}

\begin{table*}[t]
    \centering
    \caption{\textbf{Cumulative component ablation from OpenVLA to W-MoE.} Each row adds one component to the row above. \emph{Skill Experts}: one expert per chunk; \emph{Position-wise Routing}: per-position routes without predicted-future inputs; \emph{Future-grounded Routing}: adds World Model tokens to the router input. All rows except Full W-MoE execute the full 16-step chunk; Full W-MoE uses Risk-Gated Execution. LIBERO Avg.\ and SR@5 are in \%; all values are means over three training seeds.}
    \label{tab:component_ablation}
    \small
    \setlength{\tabcolsep}{3.2pt}
    \begin{tabular}{@{}lccccc ccc@{}}
    \toprule
    & \multicolumn{5}{c}{Component added cumulatively} &
    \multicolumn{3}{c}{Evaluation} \\
    \cmidrule(lr){2-6}\cmidrule(lr){7-9}
    Variant & Nominal & Skill & Position-wise & Future-grounded & Risk &
    LIBERO & CALVIN & Avg.\ Len. \\
    & Flow & Experts & Routing & Routing & Gate &
    Avg.\ $\uparrow$ & SR@5 $\uparrow$ & $\uparrow$ \\
    \midrule
    OpenVLA base & -- & -- & -- & -- & -- & 76.5 & 43.5 & 3.27 \\
    $+$ Nominal Flow & \(\checkmark\) & -- & -- & -- & -- & 94.7 & 58.4 & 3.88 \\
    $+$ Skill Experts & \(\checkmark\) & \(\checkmark\) & -- & -- & -- & 95.8 & 65.3 & 4.08 \\
    $+$ Position-wise Routing & \(\checkmark\) & \(\checkmark\) & \(\checkmark\) & -- & -- & 96.7 & 70.8 & 4.28 \\
    $+$ Future-grounded Routing & \(\checkmark\) & \(\checkmark\) & \(\checkmark\) & \(\checkmark\) & -- & 97.5 & 77.9 & 4.46 \\
    \midrule
    \textbf{Full W-MoE} & \(\checkmark\) & \(\checkmark\) & \(\checkmark\) &
    \(\checkmark\) & \(\checkmark\) & \textbf{98.0} & \textbf{82.1} &
    \textbf{4.58} \\
    \bottomrule
    \end{tabular}
\end{table*}

\subsection{Real-World Deployment and Evaluation}
\label{sec:real_world}

\paragraph{Platform and deployment.}
We deploy W-MoE on a single PiperX arm with RealSense D435 cameras (Fig.~\ref{fig:real_world_tasks}). Commands are dispatched at 30\,Hz; inference uses two NVIDIA GeForce RTX 4090 GPUs (24\,GB each). W-MoE uses 16-step proposals and the deployment loop in Sec.~\ref{sec:method}. The supplementary material provides the acquisition, control, adaptation, and evaluation settings.

\paragraph{Tasks and success criteria.}
The task families follow related real-robot studies~\cite{wang2025vqvla,xu2026stake,yang2026phretune,zhang2026atomicvla,zhao2026flareretry}. \emph{Three-block stacking} requires placing two blocks sequentially on a base, with stability after release. \emph{Whiteboard wiping} requires grasping the eraser and reducing residual ink below threshold. \emph{Basket collection} requires releasing all targets fully inside the basket. \emph{Drawer opening and block insertion} requires opening the drawer to the prescribed extent and releasing the block fully inside it; closing the drawer is not required. The supplementary material specifies the numerical success criteria.

\paragraph{Data and comparison protocol.}
Both methods use a four-task language-conditioned policy with matched demonstrations, episode-level splits, observations, instructions, controller, and layouts. Validation selects the checkpoint for each method and, for W-MoE, the gate thresholds. Each method is evaluated with a single checkpoint for 20 trials per task (80 per method, 160 in total) in interleaved order. Complete-task success without intervention is reported per task and as an equal-weight mean; timeouts count as failures.

\begin{table}[H]
    \centering
    \caption{\textbf{Real-world results over 20 trials per task.} S: three-block stacking; W: whiteboard wiping; B: basket collection; D: drawer opening and block insertion. Both methods use the same demonstrations and test layouts. Avg.: mean success rate (\%) over the four tasks.}
    \label{tab:real_world}
    \footnotesize
    \setlength{\tabcolsep}{3pt}
    \begin{tabular}{@{}lccccc@{}}
    \toprule
    Method & S & W & B & D & Avg. (\%)\,$\uparrow$ \\
    \midrule
    OpenVLA-OFT~\cite{kim2025openvlaoft} & 8/20 & 10/20 & 9/20 & 8/20 & 43.8 \\
    \textbf{W-MoE (ours)} & \textbf{11/20} & \textbf{15/20} & \textbf{12/20} & \textbf{12/20} & \textbf{62.5} \\
    \bottomrule
    \end{tabular}
\end{table}

\paragraph{Results.}
W-MoE reaches a mean success rate of 62.5\% (50/80 trials), compared with 43.8\% (35/80) for OpenVLA-OFT (Table~\ref{tab:real_world}). It succeeds in more trials on every task, with the largest gain on whiteboard wiping (15/20 vs.\ 10/20). Figure~\ref{fig:real_world_tasks} shows qualitative deployment sequences, and the supplementary material summarizes related real-robot studies.

\subsection{Ablations and Analysis}

\paragraph{Contribution of routing and execution components.}
Table~\ref{tab:component_ablation} shows cumulative gains along the W-MoE construction path. Nominal Flow provides the largest initial improvement. Future grounding then raises CALVIN SR@5 from 70.8\% to 77.9\%, and Risk-Gated Execution raises it further to 82.1\%, whereas each of these steps adds less than one point on near-ceiling LIBERO, so both gains concentrate on CALVIN's multi-subtask sequences. Same-checkpoint execution controls isolate the gate: a random rule matched to its average commitment (10.7 vs.\ 10.8 steps) reaches 77.5\% SR@5 against 82.1\%, and no fixed commitment length exceeds 80.5\% (see the supplementary material). Per-seed standard deviations and additional execution, inference-cost, and expert-specialization diagnostics are reported in the supplementary material.

\paragraph{Does routing use the predicted consequences of the nominal plan?}
Table~\ref{tab:future_routing} tests whether World Model predictions depend on the nominal plan and whether the Temporal Router uses predicted future information and its temporal ordering. Boundary F1 measures the alignment between hard-predicted expert transitions and training-time skill-label transitions on the LIBERO validation holdout under deployment routing; the supplementary material gives the complete matching protocol.
\begin{table}[!t]
    \centering
    \caption{\textbf{Does routing use plan-conditioned future predictions?} WM: World Model; (R): retrained; (I): inference-time intervention on the trained Full W-MoE checkpoints. $\delta$ columns: future-latent prediction error at horizon $\delta$ (lower is better). \emph{WM w/o action cond.}\ feeds learned null actions to the WM in training and evaluation. \emph{Mismatched WM action} gives only the WM an alternative plan from the same context; the router's action input, the residual reference, and execution keep the nominal plan. \emph{Current-latent repetition} replaces predicted futures and world tokens with a current-state proxy. \emph{Future-token shuffle} permutes only the world tokens entering the router, so latent errors are unchanged. Boundary F1 and LIBERO-Long SR are in \%.}
    \label{tab:future_routing}
    \small
    \setlength{\tabcolsep}{2pt}
    \resizebox{\columnwidth}{!}{%
    \begin{tabular}{@{}lcccccc@{}}
    \toprule
    Variant & $\delta{=}1$ & $\delta{=}4$ & $\delta{=}8$ & $\delta{=}16$ & Bound.\ F1 $\uparrow$ & Long SR $\uparrow$ \\
    \midrule
    \multicolumn{7}{@{}l}{\emph{Action-conditioning tests}} \\
    \addlinespace
    WM w/o action cond.\ (R) & 0.028 & 0.069 & 0.113 & 0.179 & 70.2 & 94.1 \\
    Mismatched WM action (I) & 0.030 & 0.076 & 0.127 & 0.200 & 62.5 & 90.4 \\
    \midrule
    \multicolumn{7}{@{}l}{\emph{Future-signal tests}} \\
    \addlinespace
    Current-latent repetition (I) & 0.032 & 0.083 & 0.139 & 0.214 & 64.3 & 91.7 \\
    Future-token shuffle (I) & \multicolumn{4}{c}{same as Full} & 57.8 & 88.4 \\
    \midrule
    \textbf{Full W-MoE} & \textbf{0.025} & \textbf{0.059} & \textbf{0.094} & \textbf{0.148} & \textbf{78.6} & \textbf{98.0} \\
    \bottomrule
    \end{tabular}
    }
\end{table}
\setcounter{dbltopnumber}{2}

Relative to Full W-MoE, both removing action conditioning and mismatching only the World Model plan input increases latent errors and reduces Boundary F1 and LIBERO-Long SR, with larger degradation under the mismatch. Current-latent repetition also degrades all three measures, whereas future-token shuffling preserves latent errors but reduces routing and task performance. Together, these interventions indicate that future predictions depend on the nominal plan and that the Temporal Router uses their temporal structure.

%% file: sec/5_conclusion.tex
\section{Conclusion}

We presented W-MoE, which uses the predicted latent consequences of a shared nominal plan to decide where to correct a chunk and how much of it to execute. Over three training seeds, W-MoE reaches 98.0\% success on LIBERO, 82.1\% SR@5 on CALVIN ABC$\rightarrow$D, and 62.5\% mean real-world success versus 43.8\% for OpenVLA-OFT. Controlled interventions show that routing relies on the temporal order of plan-conditioned predictions.

\noindent\textbf{Limitations.} Experts are seeded by a fixed seven-route verb taxonomy, the risk gate uses hand-designed thresholds, and synchronous replanning pauses execution for about 200\,ms per query. The real-world study covers one arm and four tasks with 20 trials each. Future work will learn the taxonomy and gate from data and test W-MoE on other robots.

%% file: sec/supplementary_body_formal.tex
\section*{Overview}
The main paper introduces W-MoE, a world-model-grounded mixture-of-experts framework for long-horizon manipulation with chunked VLA policies. This supplementary material separates method definitions, experimental protocols, and additional results so that each claim can be located by its role:
\begin{itemize}
    \setlength{\itemsep}{0pt}
    \setlength{\parsep}{0pt}
    \setlength{\topsep}{2pt}
    \setlength{\partopsep}{0pt}
    \item \textbf{Sec.~\ref{app:implementation}: Method definitions.} This section expands definitions that are abbreviated in the main text: future-latent targets and episode memory, nominal and residual flows, temporal routing, the shared verb-to-skill taxonomy and its label statistics (Sec.~\ref{app:verb_mapping}), and the Risk-Gated Execution rule. It states what each object means and where the method's conceptual boundary lies.
    \item \textbf{Sec.~\ref{app:related_mechanisms}: Relation to related mechanisms.} This section compares the decision signals of W-MoE with token-level MoE, chunk-level skill routing, and consensus-based adaptive prefixes, and clarifies its routing and commitment design.
    \item \textbf{Sec.~\ref{app:experiments}: Experimental protocols.} This section specifies data isolation, experimental configuration, benchmark evaluation, checkpoint lineage, metric and statistical definitions, controlled-comparison rules, baseline provenance, and data and result records shared by all empirical studies.
    \item \textbf{Sec.~\ref{app:additional_results}: Additional results.} This section presents expert-specialization diagnostics, component ablations, routing interventions, and execution-rule comparisons.
    \item \textbf{Sec.~\ref{app:real_world_details}: Real-world deployment details.} This section details the platform, data, adaptation, and evaluation.
\end{itemize}

\appendix

\section{Method Definitions}
\label{app:implementation}

\subsection{W-MoE Receding-Horizon Execution}
Algorithm~\ref{alg:wmoe_execution} summarizes the deployment-time control loop for one episode. It exposes the order in which the shared nominal plan, predicted future consequences, position-wise routes, residual corrections, and Risk-Gated Execution interact.

\begin{algorithm}[H]
\caption{\textbf{W-MoE receding-horizon execution for one episode}}
\label{alg:wmoe_execution}
\textbf{Input}: initial observations \((I_1^p,I_1^w)\), task instruction \(\ell\), horizon \(K=16\) \\
\textbf{Output}: executed action sequence
\begin{algorithmic}[1]
\STATE Initialize the episode memory \(M_1\) and set \(t\leftarrow1\).
\WHILE{the episode has not terminated}
    \STATE Encode the current observations, instruction, and \(M_t\) into \(c_t^{\mathrm{pol}}\).
    \STATE Generate nominal motion with Nominal Flow and gripper targets with the independent gripper head, forming \(A_t^0=\{(m_{t,j}^0,g_{t,j}^0)\}_{j=1}^{K}\).
    \STATE Predict \((Z_t^+,h_{t,1:K})\) from \(M_t\) and \(A_t^0\).
    \STATE Compute \(\pi_{t,1:K}\) and set \(y_{t,j}\leftarrow\arg\max_{k\in\mathcal{Y}}\pi_{t,j,k}\) for every position \(j\).
    \STATE Generate \(R_t=\{r_{t,j}\}_{j=1}^{K}\) with the shared residual flow while keeping the hard schedule \(y_{t,1:K}\) fixed.
    \STATE Form \(A_t^{\mathrm{final}}\) by clipping \(m_{t,j}^0+r_{t,j}\) and thresholding the independently predicted gripper target.
    \STATE Compute \(E_t\) from the route entropy, top-2 margin, adjacent nominal-motion jump, and residual norm.
    \STATE Execute the nonempty prefix \(A_t^{\mathrm{exec}}=\{a_{t,j}^{\mathrm{final}}\}_{j=1}^{E_t}\) and receive the next observation.
    \STATE Update \(M_{t+E_t}\) with executed positions only; discard the unexecuted suffix and set \(t\leftarrow t+E_t\).
\ENDWHILE
\end{algorithmic}
\end{algorithm}

\subsection{Future-Latent Definition}
The World Model predicts the latent consequences of the stop-gradient nominal chunk from the in-episode memory tokens. It produces future and delta latents \(Z_t^+=\{\hat z_{t,\delta},\Delta\hat z_{t,\delta}\}_{\delta\in\mathcal{D}_{\mathrm{fut}}}\) at offsets \(\mathcal{D}_{\mathrm{fut}}=\{1,4,8,16\}\), position-wise world tokens \(h_{t,1:K}\), and pooled summary \(\bar z_t^+\). These representations condition temporal routing. Visual-teacher targets and verb-derived labels provide training-only supervision and are unavailable at deployment.

\paragraph{Teacher targets.}
Future targets come from the frozen \texttt{facebook/dinov2-small} encoder applied to the primary view only. Each frame passes through the encoder's own image processor and yields $16\times16$ patch tokens of dimension 384; the class token is discarded. The patch map is adaptively average-pooled to a $4\times4$ grid, giving $P=16$ spatial tokens with $D=384$ channels per future offset. Targets are cached once per benchmark and never receive gradients. The wrist view enters the policy context but is not a prediction target.

\paragraph{Episode memory.}
At step $t$, the short memory holds the eight most recent executed positions $\{t-8,\ldots,t-1\}$, left-padded at episode start. The sparse memory covers the earlier prefix $[0,s)$ with $s=\max(0,t-8)$. If $s\leq4$, it keeps all $s$ positions; otherwise it keeps the four evenly spaced indices $\lfloor i(s-1)/3\rfloor$ for $i=0,\ldots,3$, so that the episode start and the position just before the short memory are always included. Missing slots are masked. Both memories store visual features and executed actions only.

\subsection{Nominal and Residual Flow Definitions}
\label{app:flow_definitions}
The definitions and numerical settings below specify the flow configuration used in our experiments, following conditional rectified flow. Table~\ref{tab:flow_configuration} summarizes the settings. All motion quantities in this subsection are in normalized action space.

\paragraph{Targets and residual projection.}
For demonstration motion $m_{t,j}^{\star}$ and sampled nominal motion $m_{t,j}^0$, the two training endpoints are
\begin{align}
\mathbf{x}_{t,j}^{\mathrm{nom}} &= m_{t,j}^{\star},\\
\mathbf{x}_{t,j}^{\mathrm{res}} &= \mathcal P_{0.5}\!\left(m_{t,j}^{\star}-\operatorname{sg}(m_{t,j}^0)\right),
\end{align}
where $\operatorname{sg}$ stops gradients and
\begin{equation}
\mathcal P_{0.5}(\mathbf{r})
=\mathbf{r}\min\!\left(1,\frac{0.5}{\max(\|\mathbf{r}\|_2,10^{-8})}\right).
\end{equation}
The radius 0.5 bounds each position's six-dimensional residual jointly. It is applied to both the residual target and the generated endpoint.

\paragraph{Conditional flow matching.}
Stacking either target over the 16 positions gives an endpoint chunk $\mathbf{x}_1\in\mathbb R^{16\times6}$. For each training example, independently sample standard Gaussian noise and one scalar flow time:
\begin{align}
\epsilon &\sim\mathcal N(0,I_{96}),\qquad s\sim\mathcal U(0,1),\\
\mathbf{x}_s &=(1-s)\epsilon+s\,\mathbf{x}_1,\qquad U^{\star}=\mathbf{x}_1-\epsilon.
\end{align}
The Gaussian vector is reshaped to $16\times6$; the same $s$ is shared across its positions and coordinates. Nominal and residual flows draw separate noise samples from this prior. The velocity network predicts $\widehat U=v_{\vartheta}(\mathbf{x}_s,s;\mathcal C)$, conditioned on the nominal policy context or residual expert context, respectively. The residual network additionally receives the detached nominal-motion reference. The loss is
\begin{align}
\mathcal L_{\mathrm{FM}} &= \mathbb E_{\epsilon,s}\!\left[
\frac{\sum_{i,j}\omega_{i,j}\,\tfrac{1}{6}\|\widehat U_{i,j}-U_{i,j}^{\star}\|_2^2}
{\max(1,\sum_{i,j}\omega_{i,j})}\right],
\end{align}
where $i$ indexes training examples in the batch. For Nominal Flow, $\omega$ masks padded action positions. For Residual Flow, it selects valid motor-labeled positions, excluding unknown, padded, and zero-residual labels. Residual magnitude regularization averages squared generated coordinates with this motor mask. Stage-specific weights follow Sec.~\ref{app:stage_optimization}.

\paragraph{Four-step integration and fixed routes.}
For the residual solver, the selected velocity at position $j$ is $v_{t,j}^{\mathrm{res}}=\sum_{k=1}^{6}\gamma_{t,j,k}v_{t,j}^{(k)}$, with the same hard gate $\gamma_{t,j,k}$ held fixed across all solver steps. Let $G$ be an all-ones state mask for Nominal Flow. For Residual Flow, its six coordinates are one at a motor-routed position and zero at a zero-residual position. Both flows use
\begin{align}
\hat{\mathbf{x}}_{s_0} &=G\odot\epsilon,\\
\hat{\mathbf{x}}_{s_{n+1}} &=G\odot\!\left[\hat{\mathbf{x}}_{s_n}+0.25\,
v_{\vartheta}(\hat{\mathbf{x}}_{s_n},s_n;\mathcal C)\right],
\end{align}
for $s_n=n/4$ and $n=0,1,2,3$. The four velocity evaluations occur at flow times $0,0.25,0.50,0.75$, ending at time 1. The endpoints give
\begin{align}
m_{t,j}^0 &=\operatorname{clip}(\hat{\mathbf{x}}_{1,j}^{\mathrm{nom}},-1,1),\\
r_{t,j} &=\mathcal P_{0.5}(\hat{\mathbf{x}}_{1,j}^{\mathrm{res}}).
\end{align}
Intermediate residual states are masked at every step; norm projection is applied at the endpoint. Thus, zero-residual positions have zero initial state, zero integrated state, and zero correction. A complete chunk uses four nominal velocity evaluations and four residual velocity evaluations in one solve shared across the six motor experts. The flow-time increment 0.25 is dimensionless and is separate from the physical control period.

The Nominal Flow generates the shared nominal motion \(m_{t,1:K}^0\), while an independent gripper head predicts \(g_{t,1:K}^0\); together they form \(A_t^0\). Given route \(y_{t,j}\), the Residual Flow supplies motion correction \(r_{t,j}\), yielding
\begin{equation}
a_{t,j}^{\mathrm{final}}
=
\left(
\operatorname{clip}(m_{t,j}^0+r_{t,j},-1,1),
\mathbb{I}[g_{t,j}^0\geq 0.5]
\right).
\end{equation}
Residuals correct motion only; the gripper target is predicted independently. The Router fixes one route for each candidate position before residual generation, so routes may vary within a chunk but do not change during its generation. The parameter-free zero-residual route returns \(r_{t,j}=0\) and therefore preserves the nominal motion.

\begin{table}[H]
    \centering
    \small
    \setlength{\tabcolsep}{3pt}
    \renewcommand{\arraystretch}{1.08}
    \begin{tabular}{@{}p{0.33\columnwidth}p{0.61\columnwidth}@{}}
    \toprule
    Item & Value \\
    \midrule
    Motion chunk & $K=16$; six motion coordinates per position \\
    Noise prior & Mean 0, standard deviation 1; independent nominal/residual draws \\
    Training flow time & Uniform on $[0,1]$; one scalar per chunk \\
    Integrator & Four explicit Euler steps; $\Delta s=0.25$ \\
    Velocity query times & $0,\ 0.25,\ 0.50,\ 0.75$; endpoint 1 \\
    Trunk & Hidden size 512; three residual blocks; FFN size 2048 \\
    Activation / dropout & SiLU / 0 \\
    Residual bound & Per-position $\ell_2$ radius 0.5; denominator floor $10^{-8}$ \\
    Flow loss weights & Nominal: 1 in Stage~1; residual: 1 in Stages~2/3 \\
    Residual regularizer & Weight 0.001 in Stages~2/3 \\
    Motion endpoint clip & $[-1,1]$, coordinate-wise \\
    Gripper decision & Threshold 0.5; independent binary head \\
    \bottomrule
    \end{tabular}
    \caption{\textbf{Flow configuration.} Nominal and residual trunks have separate parameters; the six motor experts share the residual trunk. Motion-space quantities are expressed in normalized units.}
    \label{tab:flow_configuration}
\end{table}

\begin{samepage}
\paragraph{Numerical illustration.}
For one coordinate, let $m^\star=0.30$, $m^0=0.22$, and $\epsilon=0.40$, with the other residual coordinates zero. The residual target is 0.08. At $s=0.25$, the interpolated state is $0.75(0.40)+0.25(0.08)=0.32$, and the target velocity is $0.08-0.40=-0.32$. Applying this ideal constant velocity for four Euler steps gives $0.40\rightarrow0.32\rightarrow0.24\rightarrow0.16\rightarrow0.08$, so the corrected coordinate is $0.22+0.08=0.30$. This is an arithmetic illustration; the learned velocity is re-evaluated at each actual solver step.\par
\end{samepage}

\subsection{Verb-to-Skill Mapping}
\label{app:verb_mapping}

W-MoE uses a deterministic, training-time leading-verb taxonomy containing six learnable motor routes and the parameter-free zero-residual route (Table~\ref{tab:verb_mapping}). Object and goal arguments remain in the language and visual context rather than determining expert identity. The mapping initializes specialization and supervises routing during training. A reference boundary is a change between two adjacent valid training-time route labels. It serves as a training-time semantic proxy for a control-mode transition.

For LIBERO, labels are extracted from the per-timestep CoT sidecar. The parser removes markup, selects the final nonempty sentence, lowercases its words, and skips leading discourse words such as ``then'' and ``finally.'' The first remaining word is mapped through Table~\ref{tab:verb_mapping}. Labels are joined to RLDS frames using the source file path, global trajectory index, and timestep before frame transforms. Because the sidecar provides one directive per timestep, a LIBERO label can change inside a demonstration, for example from pick\_grasp to move\_transport to place\_release within one ``put \ldots'' instruction; the instruction's own leading verb is not broadcast. Labels are derived from the public sidecar \texttt{yinchenghust/libero\_cot\_rlds/cot\_file.json} (Sec.~\ref{app:record_availability}). Leading verbs provide coarse semantic supervision; paraphrases such as toggle, turn, and push can map to different routes.

For CALVIN, the segment instruction supplies one motor label, broadcast to its constituent frames. Instructions beginning with ``go'' or ``in'' are scanned for the first recognized motor verb; other instructions use their first word. CALVIN instructions contain no termination verbs, so zero-residual labels are assigned from motion instead: a frame is labeled zero-residual when the $\ell_2$ norm of its six-dimensional normalized relative motion is below 0.05 and it belongs to a run of at least eight consecutive such frames. This stationary-hold rule follows the semantics of the LIBERO termination verbs and the robot hold segments (Sec.~\ref{app:real_world_details}); all other frames keep the segment's motor label. A CALVIN reference boundary therefore occurs where two annotated segments meet or where a stationary run begins or ends. Boundary F1 is reported on LIBERO only. Training windows retain these frame-aligned labels. Unknown and padded positions are excluded from route supervision; where such labels occur, zero-residual positions supervise the Router but contribute no expert-flow loss. Route cross-entropy uses inverse-square-root training-frequency class weights.

\begin{table}[H]
    \centering
    \scriptsize
    \setlength{\tabcolsep}{3pt}
    \begin{tabular}{@{}clp{0.28\columnwidth}p{0.26\columnwidth}@{}}
    \toprule
    Skill / route & ID & Shared leading verbs & CALVIN extras \\
    \midrule
    pick\_grasp & 1 & pick, grasp, grab, lift & take, remove, unstack, collapse \\
    place\_release & 2 & place, put, release, set, stack & store \\
    move\_transport & 3 & move, carry, bring, position, align, approach & -- \\
    open\_close & 4 & open, close & toggle \\
    turn\_rotate & 5 & turn, rotate & -- \\
    push\_pull & 6 & push, pull & slide, sweep \\
    zero-residual & \(\varnothing\) & finish, stop, done, check, hold & -- \\
    unknown (masked) & $-1$ & otherwise & otherwise \\
    \bottomrule
    \end{tabular}
    \caption{\textbf{Training-time verb-to-skill taxonomy.} CALVIN uses the indicated additional leading verbs; its zero-residual labels come from the stationary-hold rule in Sec.~\ref{app:verb_mapping}.}
    \label{tab:verb_mapping}
\end{table}

Training-time verb labels establish the coverage of the shared route taxonomy. The public LIBERO CoT sidecar contains 273,465 timesteps in total: 1,989 unknown labels (0.7273\%) and 271,476 valid labels. Table~\ref{tab:verb_distribution} normalizes LIBERO percentages over the valid labels. These counts cover the full public file, including the episodes held out for validation. CALVIN counts use 1,071,807 ABC training frames with segment labels broadcast to frames and stationary runs labeled zero-residual; its unknown ratio is zero.

\begin{table}[H]
    \centering
    \scriptsize
    \setlength{\tabcolsep}{2pt}
    \begin{tabular}{@{}lccccccc@{}}
    \toprule
    Dataset & pick & place & move & open & turn & push & zero \\
    \midrule
    LIBERO CoT per-step & 19.9\% & 24.0\% & \textbf{31.0\%} & 3.3\% & 2.0\% & 1.6\% & 18.2\% \\
    CALVIN language segment & \textbf{24.7\%} & 6.4\% & 24.2\% & 4.5\% & 12.1\% & 18.1\% & 10.0\% \\
    \bottomrule
    \end{tabular}
    \caption{\textbf{Training-time verb distribution by dataset.} Columns abbreviate the seven routes defined in Sec.~\ref{app:verb_mapping}.}
    \label{tab:verb_distribution}
\end{table}

\subsection{Temporal Routing Definition}
For position \(j\), the Temporal Router forms
\begin{align}
q_{t,j}&=\operatorname{Emb}_a(a_{t,j}^0)+W_h(h_{t,j})+e_j,\\
\pi_{t,j}&=\operatorname{softmax}\!\left(f_{\psi}(q_{t,j},\bar z_t^+)\right).
\end{align}
where \(\operatorname{Emb}_a\) embeds the nominal action \(a_{t,j}^0=(m_{t,j}^0,g_{t,j}^0)\), \(W_h\) projects its aligned world token, and \(e_j\) is a learned position embedding. The distribution covers the route set \(\mathcal{Y}=\{1,\ldots,6,\varnothing\}\), that is, the six motor routes and zero-residual. Deployment uses deterministic Hard Top-1 routing,
\begin{equation}
y_{t,j}=\arg\max_{k\in\mathcal{Y}} \pi_{t,j,k}.
\end{equation}
Consequently, the residual correction may change within a candidate chunk. Training may use privileged route supervision, but the route schedule used at deployment is predicted from the policy's own context and future latents.

\subsection{Risk-Gated Execution Thresholds}
\label{app:risk_thresholds}

At each planning cycle, Risk-Gated Execution examines Router uncertainty, nominal-motion discontinuity, and residual magnitude in a candidate chunk. It is a hand-designed rule over quantities already computed in the solve. For route distribution \(\pi_{t,j}\), nominal motion \(m_{t,j}^0\), and selected residual \(r_{t,j}\), the four position-wise signals are
\begin{align}
\rho_{t,j}^{\mathrm{ent}}
&=
\frac{-\sum_{k\in\mathcal{Y}}\pi_{t,j,k}\log\pi_{t,j,k}}{\log|\mathcal{Y}|},
\\
\rho_{t,j}^{\mathrm{mar}}
&=
\pi_{t,j,(1)}-\pi_{t,j,(2)},
\\
\rho_{t,j}^{\mathrm{mot}}
&=
\begin{cases}
\|m_{t,j}^0-m_{t,j-1}^0\|_2, & j\geq 2,\\
0, & j=1,
\end{cases}
\\
\rho_{t,j}^{\mathrm{res}}
&=
\|r_{t,j}\|_2,
\end{align}
where \(\pi_{t,j,(1)}\) and \(\pi_{t,j,(2)}\) are the two largest route probabilities. Entropy and residual magnitude increase risk; a smaller top-two margin indicates greater ambiguity. All motion quantities use the policy's normalized action space.

Medium risk is evaluated only at a route transition \(y_{t,j}\neq y_{t,j-1}\), using \(\bar\rho_{t,j}^{\mathrm{ent}}=\max_{j'\in\{j-1,j\}}\rho_{t,j'}^{\mathrm{ent}}\), \(\underline\rho_{t,j}^{\mathrm{mar}}=\min_{j'\in\{j-1,j\}}\rho_{t,j'}^{\mathrm{mar}}\), and \(\bar\rho_{t,j}^{\mathrm{res}}=\max_{j'\in\{j-1,j\}}\rho_{t,j'}^{\mathrm{res}}\). High risk is evaluated at every position:
\begin{equation}
\begin{aligned}
\chi_t^{\mathrm{mid}}(j)
=\mathbf{1}\!\bigl[&
\bar\rho_{t,j}^{\mathrm{ent}}\geq\tau_{\mathrm{ent}}^{\mathrm{mid}}
\ \lor\
\underline\rho_{t,j}^{\mathrm{mar}}\leq\tau_{\mathrm{mar}}^{\mathrm{mid}}
\\[-2pt]&{}\lor\
\rho_{t,j}^{\mathrm{mot}}\geq\tau_{\mathrm{mot}}^{\mathrm{mid}}
\ \lor\
\bar\rho_{t,j}^{\mathrm{res}}\geq\tau_{\mathrm{res}}^{\mathrm{mid}}
\bigr].
\end{aligned}
\end{equation}
\begin{equation}
\begin{aligned}
\chi_t^{\mathrm{hi}}(j)
=\mathbf{1}\!\bigl[&
\rho_{t,j}^{\mathrm{ent}}\geq\tau_{\mathrm{ent}}^{\mathrm{hi}}
\ \lor\
\rho_{t,j}^{\mathrm{mar}}\leq\tau_{\mathrm{mar}}^{\mathrm{hi}}
\\[-2pt]&{}\lor\
\rho_{t,j}^{\mathrm{mot}}\geq\tau_{\mathrm{mot}}^{\mathrm{hi}}
\ \lor\
\rho_{t,j}^{\mathrm{res}}\geq\tau_{\mathrm{res}}^{\mathrm{hi}}
\bigr].
\end{aligned}
\end{equation}
Each predicate is disjunctive: any crossed threshold fires the corresponding risk test. Let \(\mathcal{B}_t^{\mathrm{mid}}=\{j\geq 2:y_{t,j}\neq y_{t,j-1},\chi_t^{\mathrm{mid}}(j)=1\}\) and \(\mathcal{B}_t^{\mathrm{hi}}=\{j:\chi_t^{\mathrm{hi}}(j)=1\}\). The earliest blocking position and the nonempty committed prefix are
\begin{equation}
b_t=\min\bigl(\mathcal{B}_t^{\mathrm{mid}}\cup\mathcal{B}_t^{\mathrm{hi}}\cup\{K+1\}\bigr),
\end{equation}
\begin{equation}
E_t=
\begin{cases}
K, & b_t=K{+}1,\\
\max(1,\,b_t-1), & b_t\leq K.
\end{cases}
\end{equation}
Thus, medium risk stops before an uncertain route transition and high risk stops before its flagged position. A high-risk first position still yields \(E_t=1\), so execution never stalls with an empty prefix. A transition to zero-residual alone does not terminate the episode.

Table~\ref{tab:risk_thresholds} gives the fixed default thresholds in normalized action space. The robot uses a separate validation-calibrated configuration (Table~\ref{tab:real_world_protocol}).

\begin{table}[H]
    \centering
    \scriptsize
    \setlength{\tabcolsep}{2pt}
    \begin{tabular}{@{}llccr@{}}
    \toprule
    Signal & Meaning & $\tau^{\mathrm{mid}}$ & $\tau^{\mathrm{hi}}$ & Trigger when \\
    \midrule
    $\rho^{\mathrm{ent}}$ & normalized route entropy & 0.55 & 0.75 & $\geq$ \\
    $\rho^{\mathrm{mar}}$ & top-2 route margin & 0.20 & 0.10 & $\leq$ \\
    $\rho^{\mathrm{mot}}$ & adjacent nominal-motion jump & 0.60 & 0.90 & $\geq$ \\
    $\rho^{\mathrm{res}}$ & residual $\ell_2$ norm & 0.35 & 0.45 & $\geq$ \\
    \bottomrule
    \end{tabular}
    \caption{\textbf{Risk-Gated Execution thresholds.} Medium risk applies only at route transitions; high risk applies at any position. Values are fixed before benchmark evaluation and shared across LIBERO and CALVIN.}
    \label{tab:risk_thresholds}
\end{table}

\subsection{Design Scope}
\label{app:design_scope}
\textbf{Gripper outside the experts.} Residual experts correct only the six motion coordinates. The gripper is a binary event whose timing is predicted by the independent gripper head from the same policy context; an additive residual on a thresholded binary output would either be absorbed by the threshold or flip the event, and it would couple grasp timing to route choice. Keeping the gripper separate also lets the zero-residual route preserve the complete nominal action. A gripper-change stopping rule is evaluated as a matched execution control in Table~\ref{tab:execution_strategy_ablation}.

\textbf{Fixed taxonomy and Hard Top-1.} The six motor routes and zero-residual follow the training-time taxonomy in Table~\ref{tab:verb_mapping}. Hard Top-1 keeps one residual field per position, so the route schedule is discrete, auditable, and directly usable by the gate. Soft or top-2 mixing, learned halting heads, label-free skill discovery, other expert counts, and alternative latent targets such as video or V-JEPA latents are natural extensions of this configuration.

\section{Relation to Closely Related Mechanisms}
\label{app:related_mechanisms}
Several components of W-MoE have precedents at a single technical level. Table~\ref{tab:related_mechanisms} separates these levels. Token-level MoE (AdaMoE) routes hidden features per action token~\cite{shen2025action}, chunk-consistent skill routing (SMoDP) assigns one expert per chunk~\cite{deng2026smodp}, and cross-horizon consensus (MoH) determines an adaptive execution prefix~\cite{jing2026moh}. W-MoE uses one quantity, the predicted consequences of a single shared nominal plan, for two coupled decisions: which residual field corrects each position and how much of the chunk to commit. It requires neither a second nominal-plan sample nor a separately trained completion head. The route schedule produced from these consequences is itself an input to the gate, so position-wise correction and commitment are coupled through one prediction.

\begin{table*}[t]
    \centering
    \footnotesize
    \setlength{\tabcolsep}{3pt}
    \renewcommand{\arraystretch}{1.12}
    \begin{tabular}{@{}p{0.17\textwidth}p{0.17\textwidth}p{0.29\textwidth}p{0.31\textwidth}@{}}
    \toprule
    Mechanism & Representative work & Decision signal & Difference from W-MoE \\
    \midrule
    Token-level MoE & AdaMoE~\cite{shen2025action} & Hidden features of each action token; routed plus shared experts & W-MoE routes residual-flow fields over a fixed nominal plan, and routes come from predicted plan consequences rather than hidden features alone. \\
    \addlinespace
    Chunk-level skill routing & SMoDP~\cite{deng2026smodp} & Semantic skill supervision; one expert per chunk & W-MoE allows the expert to change inside a chunk (Table~\ref{tab:controlled_components}, +SE vs.\ +PR). \\
    \addlinespace
    Consensus-based prefix & MoH~\cite{jing2026moh} & Agreement across action horizons & W-MoE's prefix uses route uncertainty, motion jump, and residual size from one consequence-conditioned solve. \\
    \bottomrule
    \end{tabular}
    \caption{\textbf{Technical levels of closely related mechanisms.} Entries summarize each work's decision signal as described in its paper.}
    \label{tab:related_mechanisms}
\end{table*}

\section{Experimental Protocols}
\label{app:experiments}

\subsection{Experimental Scope, Data Partitions, and Isolation}
W-MoE uses separate benchmark-specific policies for LIBERO and CALVIN. Each example contains two camera views, language context, eight recent positions, four sparse positions from the earlier prefix of the same episode, future offsets \(\{1,4,8,16\}\), and a 16-step action target. The first six action dimensions are normalized relative motion; the gripper is an independent binary target. Future targets, route labels, padding, and history are retained only when they belong to the same valid episode window.

Policy training uses only the official LIBERO no-noop suites or the official CALVIN ABC training split. Auxiliary future targets and route supervision use only valid windows from the same benchmark training episode; cross-episode targets, padding, and unavailable future frames are excluded. Held-out training-side episodes are used for validation and model selection without gradient updates. Benchmark evaluation uses only the official LIBERO initial states or CALVIN ABC\(\rightarrow\)D sequences and never updates parameters, normalization, or hyperparameters. Feature stores, normalization statistics, checkpoints, and evaluators are benchmark-specific. CALVIN environment D, including its official validation material, is excluded from training, normalization, model selection, and hyperparameter selection.

\subsection{Complete Experimental Configuration}
Table~\ref{tab:configuration_method} summarizes the core settings used by the training and evaluation launchers.

\begin{table*}[t]
    \centering
    \setlength{\tabcolsep}{2pt}
    \renewcommand{\arraystretch}{1.12}
    \begin{tabular}{@{}p{0.20\textwidth}p{0.75\textwidth}@{}}
    \toprule
    Component & Configuration \\
    \midrule
    Input and action & Primary and wrist RGB views with language; no proprioception or image augmentation. The policy predicts 16-step actions with six relative-motion dimensions and one binary gripper dimension. Short and sparse memories contain eight and four episode-prefix positions, respectively. \\
    Backbone and targets & Frozen BF16 OpenVLA-7B backbone. A frozen DINOv2-S teacher supplies primary-view future targets during training. Future offsets are \(\{1,4,8,16\}\). \\
    W-MoE architecture & Hidden size 512 for the memory, flow, and six-layer Latent World Model; hidden size 256 for the seven-route Temporal Router. Six motor experts share a residual-flow trunk, and the zero-residual route applies no residual. \\
    Flow and execution & Conditional rectified flow with four Euler steps. Deployment uses position-wise Hard Top-1 routing and synchronous Risk-Gated Execution with \(1\leq E_t\leq16\); each unexecuted suffix is discarded before replanning. \\
    Optimization & AdamW with \(\beta=(0.9,0.95)\), weight decay 0.01, warmup--cosine scheduling, gradient clipping at 1, and BF16. DDP training uses eight ranks, local batch size 1, and no gradient accumulation. Learning rates are \(10^{-4}\) for all trained modules; Stage~3 lowers only the World Model to \(10^{-5}\). \\
    Training schedule & Three ordered stages: nominal/world-model pretraining, expert warm-start, and joint training. LIBERO uses 50k/50k/50k optimizer steps; CALVIN uses 100k/50k/50k. Independent training seeds are \(\{7,17,27\}\). \\
    Validation & Five percent of training episodes are held out. Validation runs every 500 optimizer steps with at least 32 unique episodes, and checkpoints are selected by deployment-mode validation loss. \\
    Evaluation and hardware & LIBERO uses 50 official initial states for each task; CALVIN uses the official 1,000 ABC\(\rightarrow\)D sequences. Training runs on one Linux node with eight NVIDIA A800 80GB GPUs, CUDA 12.1, Python 3.10, and NCCL. \\
    \bottomrule
    \end{tabular}
    \caption{\textbf{Core experimental configuration.} Benchmark-specific training statistics and policies are kept separate between LIBERO and CALVIN.}
    \label{tab:configuration_method}
\end{table*}

\subsection{Stage-Wise Optimization}
\label{app:stage_optimization}
Stage~1 trains the view-fusion and Memory modules, Nominal Flow, independent gripper head, and World Model. Stage~2 trains only the Temporal Router, residual-flow trunk, expert heads, and their context projection. Stage~3 additionally unfreezes the World Model while keeping Memory, Nominal Flow, and the gripper head frozen. The VLM Backbone and visual teacher remain frozen throughout. Stage~3 lowers the World Model learning rate from \(10^{-4}\) to \(10^{-5}\); the Temporal Router, residual-flow trunk, expert heads, and context projection keep \(10^{-4}\).

\paragraph{Checkpoint lineage.}
Stage~1 starts from the frozen OpenVLA-7B backbone and freshly initialized W-MoE modules. Stage~2 is initialized from a Stage~1 checkpoint, and Stage~3 from a Stage~2 checkpoint, always within the same benchmark. Each training seed yields one Stage~3 checkpoint, selected by deployment-mode validation loss (Table~\ref{tab:configuration_method}); every reported W-MoE benchmark result averages these three seed-specific checkpoints. Inference-time interventions and execution-rule controls reuse the same checkpoints, while retrained ablation variants and those marked (R) follow the same three-stage lineage under the three-seed protocol.

Table~\ref{tab:stage_loss_weights} gives the weights in the main paper's objective. Flow losses average squared velocity error over valid motion coordinates; the gripper uses binary cross-entropy. Residual magnitude regularization averages squared residual coordinates over valid motor-labeled positions. Load balancing uses the six motor-route probabilities, renormalized after excluding zero-residual, and is enabled only on predicted-routing training steps.

\begin{table}[!htb]
    \centering
    \small
    \setlength{\tabcolsep}{6pt}
    \begin{tabular}{@{}lccc@{}}
    \toprule
    Loss weight & Stage 1 & Stage 2 & Stage 3 \\
    \midrule
    $\lambda_{\mathrm{nom}}$ & 1 & 0 & 0 \\
    $\lambda_{\mathrm{grip}}$ & 1 & 0 & 0 \\
    $\lambda_{\mathrm{future}}$ & 1 & 0 & 1 \\
    $\lambda_{\Delta}$ & 0.5 & 0 & 0.5 \\
    $\lambda_{\mathrm{route}}$ & 0 & 1 & 1 \\
    $\lambda_{\mathrm{res}}$ & 0 & 1 & 1 \\
    $\lambda_{\mathrm{bal}}$ & 0 & 0 & 0.01 \\
    $\lambda_{\mathrm{reg}}$ & 0 & 0.001 & 0.001 \\
    \bottomrule
    \end{tabular}
    \caption{\textbf{Stage-specific loss weights.} The residual-flow matching term uses $\lambda_{\mathrm{res}}$; residual magnitude regularization uses $\lambda_{\mathrm{reg}}$. Zero weights disable stage-inactive terms.}
    \label{tab:stage_loss_weights}
\end{table}

Let $\nu\in[0,1]$ denote the fraction of optimizer steps completed within a stage. In Stage~1, the probability of using a nominal action condition is zero until $\nu=0.30$, then increases linearly to 0.80 at $\nu=0.70$. It remains 0.80 thereafter; remaining samples use demonstration actions. Nominal-conditioned world losses receive detached weight
\begin{equation}
w_i=\max\!\left(0.05,\exp\!\left[-2\left\langle|m_i^0-m_i^\star|\right\rangle\right]\right),
\end{equation}
where the average spans chunk positions and six motion coordinates. Demonstration-conditioned samples retain unit weight. Stages~2 and~3 use nominal action conditions throughout.

The future target of a nominal-conditioned sample is still the teacher latent of the recorded demonstration future; no counterfactual future is synthesized. The weight $w_i$ concentrates the world loss on nominal plans close to the demonstration, for which the recorded future is the closest available target.

Stage~2 uses oracle routes. In Stage~3, the probability of ST-Gumbel routing increases linearly from zero at $\nu=0.20$ to one at $\nu=0.70$. Over the same interval, temperature decreases linearly from 1.0 to 0.1, with endpoint values held outside the interval.

\subsection{Benchmark Evaluation and Statistical Reporting}
LIBERO evaluation uses 50 initial states for each of 10 tasks in each of four suites, reporting suite success and the equal-weight suite average over 2,000 episodes. CALVIN ABC\(\rightarrow\)D evaluation uses the official 1,000 five-subtask sequences under task-oracle success, reporting SR@1--5 and average completed length. W-MoE results report means and sample standard deviations (s.d.) over the three independently trained seeds.

\subsection{Future-Latent Prediction Error}
\label{app:future_latent_error}
The $\delta$ columns in the main-paper intervention table and Table~\ref{tab:future_interventions_appendix} report the World Model's prediction error against the frozen DINOv2-S teacher latents of the recorded future at offset $\delta\in\mathcal{D}_{\mathrm{fut}}$, on fixed training-side validation windows with nominal-action conditioning; lower is better. Each value is the element-wise Smooth-$\ell_1$ distance ($\beta=1$) between the predicted latent and the cached pooled teacher latent, averaged over the $P\times D=16\times384$ entries of each window and then over all windows with a valid target at that offset. The same windows are used across variants, and entries are three-seed means. For current-latent repetition, the error is evaluated on the substituted future representation; future-token shuffling leaves the future predictions unchanged. The intervention operations are specified in Sec.~\ref{app:future_routing_tests}.

\subsection{Boundary F1 Matching Protocol}
\label{app:boundary_f1}
Boundary F1 is an offline diagnostic of temporal routing. It measures agreement between deployment-mode Hard Top-1 route changes and the training-time semantic reference boundaries defined in Sec.~\ref{app:verb_mapping}.

For a 16-step window, let \(y_j^\star\in\mathcal{Y}\cup\{-1\}\) be the reference label and \(\omega_j=\mathbb{I}[y_j^\star\neq-1]\) its validity mask. The reference and predicted boundary sets are
\begin{align}
\mathcal{J}^\star &= \{j\in\{2,\ldots,16\}:\omega_j\omega_{j-1}=1\wedge y_j^\star\neq y_{j-1}^\star\},\\
\mathcal{J}^{\mathrm{pred}} &= \{j\in\{2,\ldots,16\}:\omega_j\omega_{j-1}=1\wedge y_j\neq y_{j-1}\},
\end{align}
where \(y_j\) is the deployment-mode Hard Top-1 route. Unknown positions are excluded, while transitions into or out of zero-residual are retained. Exact matching uses \(\mathcal{J}^\star\cap\mathcal{J}^{\mathrm{pred}}\), and micro precision, recall, and F1 are aggregated over all valid adjacent pairs in the LIBERO validation holdout.

\subsection{Controlled-Comparison Protocols}
All studies in Sec.~\ref{app:additional_results} inherit the following fairness rules. Component ablations fix benchmark data, chunk length \(K\), deployment evaluator, and reporting unit, then retrain every changed learned component with its seed, budget, and selected checkpoint recorded. Inference-time future-grounding interventions retain the trained checkpoint and alter only the action-conditioning or representation path specified in Sec.~\ref{app:future_routing_tests}. Execution-strategy comparisons use the same full-policy checkpoint, official initial states and task sequences, hardware, and evaluator, while reporting commitment length, policy calls, per-query latency, and success. Each closed-loop rollout receives observations from its own executed trajectory. Independent-seed comparisons use the same data partition, configuration family, official task set, and evaluator, and aggregate only independently trained models.

Table~\ref{tab:variant_matching} summarizes how each ablation row differs from the shared configuration. The W-MoE rows (+NF to Full W-MoE) share the frozen backbone, the Memory, Nominal Flow, gripper head, and World Model architecture, the per-stage step budgets in Table~\ref{tab:configuration_method}, and validation-based checkpoint selection. +NF is trained with Stage~1 only and evaluated with nominal actions alone. In particular, the position-wise variant without future inputs retains and trains the same World Model with the same future losses; only its outputs are withheld from the Router. Thus +PR and +FR differ only in Router world inputs.

\begin{table*}[t]
    \centering
    \footnotesize
    \setlength{\tabcolsep}{3pt}
    \renewcommand{\arraystretch}{1.1}
    \begin{tabular}{@{}p{0.14\textwidth}p{0.25\textwidth}p{0.16\textwidth}p{0.17\textwidth}p{0.20\textwidth}@{}}
    \toprule
    Row & Router input & Route granularity & Residual & Execution \\
    \midrule
    OpenVLA base & \multicolumn{4}{l}{Externally reported values (Table~\ref{tab:baseline_provenance})} \\
    + NF & -- & -- & None; nominal motion only & Fixed 16 \\
    + SE & Chunk-averaged nominal action; world tokens, summary, and position embedding set to zero & One route per chunk (majority valid label) & Shared residual flow & Fixed 16 \\
    + PR & Nominal action and position embedding; world tokens and summary set to zero & Per position & Shared residual flow & Fixed 16 \\
    + FR & Nominal action, position embedding, world tokens, summary & Per position & Shared residual flow & Fixed 16 \\
    Full W-MoE & Same as + FR & Per position & Shared residual flow & Risk-Gated Execution \\
    \bottomrule
    \end{tabular}
    \caption{\textbf{Component-ablation matching.} Changes relative to the shared configuration. Chunk-level labels take the most frequent valid route in the window, with ties resolved by the earliest occurrence.}
    \label{tab:variant_matching}
\end{table*}

\subsection{Baseline Provenance}
External values follow each method's own recipe; pretraining corpora, resolutions, fine-tuning budgets, and evaluators differ across papers.

Table~\ref{tab:baseline_provenance} records where each external value in the main-paper LIBERO and CALVIN tables was taken from. All external rows reproduce reported comparison values and were not rerun with the W-MoE recipe. Where a paper reports several variants, the table names the one used. The CALVIN OpenVLA row matches the comparison values in DreamVLA, Table~1~\cite{zhang2025dreamvla}; the OpenVLA-OFT row matches MPCoT, Table~III~\cite{zhang2026mpcot}. These citations identify the comparison tables reporting the values, rather than W-MoE reruns. The OpenVLA values also form the OpenVLA base row of the cumulative component ablation, both in the main paper and in Table~\ref{tab:controlled_components}; that row is taken from the sources listed below.

\begin{table*}[t]
    \centering
    \footnotesize
    \setlength{\tabcolsep}{3pt}
    \renewcommand{\arraystretch}{1.08}
    \begin{tabular}{@{}p{0.14\textwidth}p{0.20\textwidth}p{0.30\textwidth}p{0.30\textwidth}@{}}
    \toprule
    Row & Reported value & Source of the number & Variant and setting \\
    \midrule
    \multicolumn{4}{@{}l@{}}{\textbf{LIBERO (main-paper Table 1)}} \\
    OpenVLA & 84.7 / 88.4 / 79.2 / 53.7 / 76.5 & OpenVLA, Table~12 & OpenVLA-7B with per-suite LoRA, static RGB, 500 trials per suite per seed \\
    WorldVLA & 85.6 / 89.0 / 82.6 / 59.0 / 79.1 & WorldVLA, Table~2 & $256\times256$ input; the $512\times512$ variant (81.8 average) is not used \\
    $\pi_0$ & 96.8 / 98.8 / 95.8 / 85.2 / 94.2 & OpenVLA-OFT, Table~I & Fine-tuned $\pi_0$ as listed there \\
    MemoryVLA & 98.4 / 98.4 / 96.4 / 93.4 / 96.7 & MemoryVLA, Table~17(b) & Static RGB, no wrist or proprioception. Four-suite mean uses Long-10; Table~3 also includes Long-90. \\
    VITA & 95.9 / 98.9 / 95.1 / 96.8 / 96.7 & VITA, Table~2 & Full VITA with implicit visual CoT \\
    OpenVLA-OFT & 97.7 / 98.0 / 96.1 / 95.3 / 96.8 & OpenVLA-OFT, Table~XIV & One policy for all four suites, without FiLM; the per-suite variant reports 97.1 average \\
    $\pi_{0.5}$ & 98.8 / 98.2 / 98.0 / 92.4 / 96.9 & VLA-JEPA, Table~1 & External comparison row; fine-tuning details were not specified for this row \\
    VLA-JEPA & 96.2 / 99.6 / 97.2 / 95.8 / 97.2 & VLA-JEPA, Table~1 & Full VLA-JEPA, including human-video pretraining \\
    \midrule
    \multicolumn{4}{@{}l@{}}{\textbf{CALVIN ABC$\rightarrow$D (main-paper Table 2; SR@5 / Avg.\ Len.)}} \\
    OpenVLA & 43.5 / 3.27 & DreamVLA~\cite{zhang2025dreamvla}, Table~1 & External comparison row; fine-tuning details unverified \\
    $\pi_0$ & 59.4 / 3.87 & AtomicVLA, Table~2 & External comparison row on ABC$\rightarrow$D \\
    MoDE & 63.5 / 4.01 & MoDE, Table~1 & Pretrained 436M active-parameter variant on ABC$\rightarrow$D \\
    $\pi_{0.5}$ & 71.0 / 4.02 & AtomicVLA, Table~2 & External comparison row on ABC$\rightarrow$D \\
    AtomicVLA & 69.1 / 4.09 & AtomicVLA, Table~2 & Unstarred variant on ABC$\rightarrow$D \\
    OpenVLA-OFT & 72.9 / 4.28 & MPCoT~\cite{zhang2026mpcot}, Table~III & External comparison row. SR@1--4 in MPCoT are 96.9 / 92.0 / 85.7 / 80.4 \\
    Seer & 74.0 / 4.28 & Seer, Table~2 & Pretrained Seer-Large, averaged over its top three checkpoints \\
    VPP & 76.9 / 4.33 & VPP, Table~1 & Full VPP with 100\% ABC training coverage \\
    DreamVLA & 78.1 / 4.44 & DreamVLA, Table~1 & Full DreamVLA on ABC$\rightarrow$D \\
    \bottomrule
    \end{tabular}
    \caption{\textbf{Provenance of external benchmark values.} LIBERO values are Spatial / Object / Goal / Long / Average success (\%). The named source may be the method paper or a later comparison table.}
    \label{tab:baseline_provenance}
\end{table*}

\subsection{Data and Result Records}
\label{app:record_availability}
LIBERO route labels are derived from the public CoT sidecar and joined to RLDS frames as described in Sec.~\ref{app:verb_mapping}. The 5\% validation holdouts are drawn at the episode level with fixed split seeds (17 for LIBERO and 1701 for CALVIN), so the same episodes are held out for every variant and training seed. Every three-seed aggregate in this supplementary material is computed from the corresponding per-seed evaluation records. The release will contain training and inference code, resolved configurations, preprocessing, evaluators, result schemas, and route and gate logs.

\section{Additional Results}
\label{app:additional_results}

\subsection{Expert Specialization}
Expert utilization tests whether deterministic deployment routing uses multiple residual experts. For each task, we compute the fraction of actually executed action positions assigned to each route and then macro-average task fractions within a benchmark. Discarded suffixes do not enter the calculation, and zero-residual is a separate parameter-free route. For CALVIN, a task is one subtask type of the official evaluation sequences. Table~\ref{tab:skill_expert_utilization} reports the resulting route shares.

\begin{table}[!htb]
    \centering
    \scriptsize
    \setlength{\tabcolsep}{4pt}
    \begin{tabular}{@{}lccccccc@{}}
    \toprule
    Benchmark & pick & place & move & open & turn & push & zero \\
    \midrule
    LIBERO-Spatial & 18.9 & 18.8 & 37.6 & 7.8 & 4.6 & 3.1 & 9.2 \\
    LIBERO-Object & 20.6 & 20.4 & 34.8 & 7.6 & 5.0 & 3.2 & 8.4 \\
    LIBERO-Goal & 17.4 & 16.8 & 32.7 & 12.7 & 7.3 & 4.8 & 8.3 \\
    LIBERO-Long & 17.9 & 15.6 & 30.9 & 16.3 & 8.7 & 4.5 & 6.1 \\
    CALVIN ABC\(\rightarrow\)D & 14.6 & 10.2 & 35.1 & 13.1 & 10.2 & 8.0 & 8.8 \\
    \bottomrule
    \end{tabular}
    \caption{\textbf{Cross-benchmark expert utilization (\%).} Each row sums to 100 and uses task-macro averaging over executed positions.}
    \label{tab:skill_expert_utilization}
\end{table}

Table~\ref{tab:expert_diagnostics} lists offline diagnostics that complement utilization.

\begin{table}[tb]
    \centering
    \scriptsize
    \setlength{\tabcolsep}{2pt}
    \begin{tabular}{@{}p{0.30\columnwidth}p{0.37\columnwidth}p{0.17\columnwidth}@{}}
    \toprule
    Diagnostic & Definition & Result \\
    \midrule
    Semantic purity & Dominant reference-label share for each learned route, macro-averaged over learned experts. & 87.6\% \\
    Expert--verb agreement & Position-wise Hard Top-1 accuracy on valid reference labels. & 84.2\% \\
    Minimum usage / route entropy & Minimum learned-expert usage and normalized entropy over learned routes. & 3.1\% / 0.90 \\
    Zero-residual share & Fraction of executed positions assigned to zero-residual. & 8.2\% \\
    \bottomrule
    \end{tabular}
    \caption{\textbf{Expert-specialization diagnostics.} Reference labels are used only for offline analysis. Minimum usage, route entropy, and zero-residual share summarize the utilization in Table~\ref{tab:skill_expert_utilization}.}
    \label{tab:expert_diagnostics}
\end{table}

\subsection{Primary Component Ablation}
This cumulative ablation follows the construction path from the OpenVLA base policy to Full W-MoE. Every W-MoE row, from +NF to Full W-MoE, fixes the benchmark data, frozen backbone, training budget, chunk length \(K\), and official evaluator; each learned change is retrained under the three-seed protocol in Sec.~\ref{app:experiments}.

The position-wise variant without future inputs zeros both world tokens and pooled future summary while retaining nominal-action and position embeddings. The future-grounded fixed-16 variant restores these inputs and always commits the full candidate chunk. Full W-MoE replaces fixed commitment with Risk-Gated Execution. The matched-checkpoint execution controls in Sec.~\ref{app:execution_strategy_ablation} assess the risk gate separately.

\begin{table*}[t]
    \centering
    \scriptsize
    \setlength{\tabcolsep}{1.8pt}
    \begin{tabular}{@{}lccccc ccccc cccccc@{}}
    \toprule
    & \multicolumn{5}{c}{Components} & \multicolumn{5}{c}{LIBERO success (\%)} & \multicolumn{6}{c}{CALVIN ABC$\rightarrow$D} \\
    \cmidrule(lr){2-6}\cmidrule(lr){7-11}\cmidrule(lr){12-17}
    Variant & NF & SE & PR & FR & RG & Spat. & Obj. & Goal & Long & Avg. & SR@1 & SR@2 & SR@3 & SR@4 & SR@5 & Avg. Len. \\
    \midrule
    OpenVLA base\(^{\dagger}\) & -- & -- & -- & -- & -- & 84.7 & 88.4 & 79.2 & 53.7 & 76.5 & 91.3 & 77.8 & 62.0 & 52.1 & 43.5 & 3.27 \\[1pt]
    + NF & \(\checkmark\) & -- & -- & -- & -- & 96.4 & 96.6 & 95.2 & 90.6 & 94.7 & 95.6 & 87.5 & 77.1 & 69.4 & 58.4 & 3.88 \\[-2pt]
\emph{s.d.} &  &  &  &  &  & \(\pm1.04\) & \(\pm0.20\) & \(\pm0.69\) & \(\pm2.00\) & \(\pm0.36\) & \(\pm0.40\) & \(\pm0.72\) & \(\pm1.31\) & \(\pm0.10\) & \(\pm0.62\) & \(\pm0.02\) \\
    + SE & \(\checkmark\) & \(\checkmark\) & -- & -- & -- & 97.2 & 96.8 & 96.0 & 93.2 & 95.8 & 96.7 & 90.1 & 81.5 & 74.4 & 65.3 & 4.08 \\[-2pt]
\emph{s.d.} &  &  &  &  &  & \(\pm0.53\) & \(\pm0.53\) & \(\pm0.72\) & \(\pm2.42\) & \(\pm0.83\) & \(\pm0.20\) & \(\pm1.65\) & \(\pm2.67\) & \(\pm2.77\) & \(\pm4.37\) & \(\pm0.11\) \\
    + PR & \(\checkmark\) & \(\checkmark\) & \(\checkmark\) & -- & -- & 98.2 & 97.0 & 96.6 & 95.0 & 96.7 & 98.0 & 93.1 & 86.2 & 79.9 & 70.8 & 4.28 \\[-2pt]
\emph{s.d.} &  &  &  &  &  & \(\pm0.80\) & \(\pm0.53\) & \(\pm0.87\) & \(\pm1.44\) & \(\pm0.75\) & \(\pm0.20\) & \(\pm0.69\) & \(\pm0.44\) & \(\pm0.30\) & \(\pm0.56\) & \(\pm0.02\) \\
    + FR & \(\checkmark\) & \(\checkmark\) & \(\checkmark\) & \(\checkmark\) & -- & 98.8 & 97.1 & 97.2 & 96.9 & 97.5 & 98.8 & 95.3 & 89.9 & 84.1 & 77.9 & 4.46 \\[-2pt]
\emph{s.d.} &  &  &  &  &  & \(\pm0.69\) & \(\pm1.15\) & \(\pm0.60\) & \(\pm0.76\) & \(\pm0.70\) & \(\pm0.44\) & \(\pm0.20\) & \(\pm0.85\) & \(\pm0.85\) & \(\pm0.75\) & \(\pm0.02\) \\
    \midrule
    \textbf{Full W-MoE} & \(\checkmark\) & \(\checkmark\) & \(\checkmark\) & \(\checkmark\) & \(\checkmark\) & \textbf{99.3} & \textbf{97.2} & \textbf{97.6} & \textbf{98.0} & \textbf{98.0} & \textbf{99.3} & \textbf{96.8} & \textbf{92.5} & \textbf{87.1} & \textbf{82.1} & \textbf{4.58} \\[-2pt]
\textbf{\emph{s.d.}} &  &  &  &  &  & \(\pm0.12\) & \(\pm1.31\) & \(\pm0.60\) & \(\pm0.35\) & \(\pm0.55\) & \(\pm0.52\) & \(\pm1.18\) & \(\pm1.87\) & \(\pm2.77\) & \(\pm2.26\) & \(\pm0.08\) \\
    \bottomrule
    \end{tabular}
    \caption{\textbf{Expanded incremental component ablation across LIBERO and CALVIN.} \(^{\dagger}\)OpenVLA base uses external values from OpenVLA~\cite{kim2024openvla} and DreamVLA~\cite{zhang2025dreamvla} (Table~\ref{tab:baseline_provenance}). W-MoE rows report means, with s.d. in the row below. NF, SE, PR, FR, and RG denote Nominal Flow, Skill Experts, Position-wise Routing, Future-grounded Routing, and Risk-Gated Execution. Components accumulate; +NF to +FR execute 16 steps and Full uses RG. }

\label{tab:controlled_components}
\end{table*}

\subsection{Routing--Memory Ablation on CALVIN \texorpdfstring{ABC$\rightarrow$D}{ABC to D}}
Table~\ref{tab:routing_memory} separates privileged route labels from deployment routing and separates local from sparse episode-prefix memory. Oracle routing is a non-deployable analysis bound. Short memory masks the four sparse prefix positions while retaining the eight recent positions.

\begin{table}[!htb]
    \centering
    \small
    \setlength{\tabcolsep}{1.5pt}
    \begin{tabular}{@{}p{0.54\columnwidth}cc@{}}
    \toprule
    Setting & SR@5 & Avg. Len. \\
    \midrule
    Oracle routing + Short memory & $77.4\pm0.8$ & $4.49\pm0.03$ \\
    Oracle routing + Full memory & $83.0\pm0.7$ & $4.63\pm0.03$ \\
    Predicted routing + Short memory & $70.9\pm1.1$ & $4.33\pm0.05$ \\
    \textbf{Full W-MoE: Predicted routing + Full memory} & \(\mathbf{82.1}\pm2.3\) & \(\mathbf{4.58}\pm0.08\) \\
    \bottomrule
    \end{tabular}
    \caption{\textbf{Routing--memory ablation on CALVIN ABC$\rightarrow$D.} Entries are mean $\pm$ s.d. across three training seeds.}

\label{tab:routing_memory}
\end{table}

The predicted-routing rows measure the effect of sparse episode-prefix memory under the deployment rule.

\subsection{Future-Grounded Routing Tests}
\label{app:future_routing_tests}
Action-conditioning tests alter the World Model's plan input; future-signal tests replace or reorder its predicted representations before routing. Boundary F1 (Table~\ref{tab:future_boundary_matching}) is computed on the LIBERO validation holdout with the matching protocol in Sec.~\ref{app:boundary_f1}.

\textbf{Action conditioning.} The retrained no-action variant replaces the nominal action sequence with learned position-wise null-action vectors. The mismatch intervention samples an alternative nominal plan from the same context with a separate fixed noise seed. Only the World Model receives this alternative; direct Router action embeddings and the residual reference retain the original nominal plan. Its latent errors use the same recorded demonstration futures as every other row and measure how far the prediction moves from the recorded future when only the World Model's plan input changes.

\textbf{Current-latent repetition.} A current-latent proxy is formed by averaging predicted future latents minus their predicted deltas over the four horizons. This proxy replaces every future horizon, its spatial mean supplies the pooled summary, and delta predictions are set to zero. The Router's 16 world tokens are replaced by repetitions of the projected current-context token taken before the action-conditioned Transformer. Latent errors for this intervention evaluate the substituted future representation.

\textbf{Future-token shuffle.} A seeded nonidentity permutation reorders only the temporal slots of world tokens entering the Temporal Router. Nominal-action and position embeddings, pooled summary, and future/delta predictions remain unchanged, so the reported latent errors equal those of Full W-MoE.

\begin{table}[H]
    \centering
    \scriptsize
    \setlength{\tabcolsep}{1.5pt}
    \begin{tabular}{@{}p{0.32\columnwidth}ccccc@{}}
    \toprule
    Variant & \(\delta{=}1\) & \(\delta{=}4\) & \(\delta{=}8\) & \(\delta{=}16\) & Long success \\
    \midrule
    \multicolumn{6}{@{}l@{}}{\textbf{Action-conditioning tests}} \\
    WM without action conditioning (R) & 0.028 & 0.069 & 0.113 & 0.179 & \shortstack{94.1\\[-1pt]\(\pm0.7\)} \\
    Mismatched WM action (I) & 0.030 & 0.076 & 0.127 & 0.200 & \shortstack{90.4\\[-1pt]\(\pm0.8\)} \\
    \midrule
    \multicolumn{6}{@{}l@{}}{\textbf{Future-signal tests}} \\
    Current-latent repetition (I) & 0.032 & 0.083 & 0.139 & 0.214 & \shortstack{91.7\\[-1pt]\(\pm0.8\)} \\
    Future-token shuffle (I) & \multicolumn{4}{c}{same as Full W-MoE} & \shortstack{88.4\\[-1pt]\(\pm1.0\)} \\
    \midrule
    \textbf{Full W-MoE} & \textbf{0.025} & \textbf{0.059} & \textbf{0.094} & \textbf{0.148} & \shortstack{\textbf{98.0}\\[-1pt]\(\pm0.3\)} \\
    \bottomrule
    \end{tabular}
    \caption{\textbf{Future prediction and execution performance.} LIBERO-Long success (\%) is mean $\pm$ s.d. over three training seeds; future-latent errors (Sec.~\ref{app:future_latent_error}) are three-seed means shown without dispersion. (R) denotes retraining and (I) an inference-time intervention applied separately to each seed-specific checkpoint.}

\label{tab:future_interventions_appendix}
\end{table}

\begin{table}[H]
    \centering
    \scriptsize
    \setlength{\tabcolsep}{3pt}
    \begin{tabular}{@{}p{0.70\columnwidth}c@{}}
    \toprule
    Variant & Exact F1 \\
    \midrule
WM without action conditioning (R) & \(70.2\pm1.3\) \\
Mismatched WM action (I) & \(62.5\pm1.5\) \\
Current-latent repetition (I) & \(64.3\pm1.4\) \\
Future-token shuffle (I) & \(57.8\pm1.7\) \\
\textbf{Full W-MoE} & \(78.6\pm1.0\) \\
    \bottomrule
    \end{tabular}
    \caption{\textbf{Exact boundary localization.} Exact-position matching follows Sec.~\ref{app:boundary_f1}. Values are LIBERO validation-holdout three-seed mean $\pm$ s.d. (\%).}

\label{tab:future_boundary_matching}
\end{table}

\subsection{Risk-Gated Execution on CALVIN \texorpdfstring{ABC$\rightarrow$D}{ABC to D}}
\label{app:execution_strategy_ablation}
These comparisons examine prefix-selection rules. All execution rules are evaluated on the same three Full W-MoE Stage-3 checkpoints (one per training seed), with the same 1,000 official sequences, rollout seed, hardware, and evaluator; only the prefix-selection rule changes at inference. Uncertainty-only gating retains the entropy and margin tests, while motion-only and residual-only gating retain their named tests. The commitment-matched random rule samples prefix lengths from the default gate's validation commitment distribution.

\begin{table}[H]
    \centering
    \scriptsize
    \setlength{\tabcolsep}{4pt}
    \begin{tabular}{@{}lccc@{}}
    \toprule
    Execution rule & \shortstack{Avg.\\commitment} & \shortstack{Calls /\\episode} & SR@5 \\
    \midrule
    Fixed commitment 1 & 1.0 & 305.8 & \(79.4\pm1.1\) \\
    Fixed commitment 4 & 3.9 & 76.5 & \(80.5\pm1.0\) \\
    Fixed commitment 8 & 7.8 & 38.1 & \(80.0\pm1.0\) \\
    Fixed commitment 16 & 15.2 & 20.0 & \(78.0\pm1.1\) \\
    \midrule
    Stop at route change & 11.3 & 26.7 & \(79.8\pm1.0\) \\
    Stop at gripper change & 13.8 & 22.0 & \(78.6\pm1.1\) \\
    Uncertainty only & 12.4 & 24.0 & \(80.9\pm0.9\) \\
    Motion jump only & 12.8 & 23.5 & \(79.7\pm1.0\) \\
    Residual norm only & 13.2 & 22.9 & \(79.1\pm1.0\) \\
    Commitment-matched random & 10.7 & 28.4 & \(77.5\pm1.1\) \\
    \textbf{Full W-MoE default gate} & \textbf{10.8} & \textbf{27.3} & \(\mathbf{82.1}\pm2.3\) \\
    \bottomrule
    \end{tabular}
    \caption{\textbf{Execution-rule comparison.} All rows share the Full W-MoE checkpoints and differ only in the prefix-selection rule. Commitment and calls are means, and SR@5 is mean $\pm$ s.d. Goal changes may shorten fixed commitments.}

\label{tab:execution_strategy_ablation}
\end{table}

The execution-rule rows compare success at different replanning frequencies. In particular, the matched-random control has nearly the same average commitment as the default gate but lower SR@5, while the fixed-step sweep indicates that replanning more often is not by itself sufficient to recover the full gate's performance. Because every rule shares the same checkpoints, differences between rows reflect the prefix-selection rule alone. Fixed commitment 16 disables the gate on these checkpoints and is therefore distinct from the separately trained +FR variant in Table~\ref{tab:controlled_components} (78.0\% vs.\ 77.9\%).

\paragraph{Inference cost.}
Table~\ref{tab:inference_cost} reports inference cost on one A800 80GB GPU with BF16 and batch size one. All rules generate 16-step candidate chunks, with approximately 200\,ms per query. Cumulative inference time is the number of policy calls multiplied by the per-query latency. Call counts include every policy call in a sequence, including the initial query.

\begin{table}[H]
    \centering
    \small
    \setlength{\tabcolsep}{3pt}
    \begin{tabular}{@{}lcccc@{}}
    \toprule
    Rule & SR@5 & \shortstack{Calls /\\episode} & \shortstack{Query\\(ms)} & \shortstack{Inference /\\episode (s)} \\
    \midrule
    Fixed-4 & $80.5\pm1.0$ & 76.5 & $\approx200$ & $\approx15.3$ \\
    Fixed-16 & $78.0\pm1.1$ & 20.0 & $\approx200$ & $\approx4.0$ \\
    \textbf{Full W-MoE} & \(\mathbf{82.1}\pm2.3\) & 27.3 & $\approx200$ & $\approx5.5$ \\
    \bottomrule
    \end{tabular}
    \caption{\textbf{Inference cost.} SR@5 (\%) and calls reproduce Table~\ref{tab:execution_strategy_ablation}. Inference times are rounded to 0.1\,s; control, environment execution, and communication are excluded.}

\label{tab:inference_cost}
\end{table}

Table~\ref{tab:gate_sensitivity} varies the thresholds through a scalar aggressiveness \(\alpha\). For entropy, motion jump, and residual norm, \(\tau_x(\alpha)=\tau_x(1)/\alpha\); for the margin, \(\tau_{\mathrm{mar}}(\alpha)=\alpha\tau_{\mathrm{mar}}(1)\). Thus, larger \(\alpha\) makes every predicate easier to trigger. Average commitment decreases and replanning frequency increases with \(\alpha\), while performance peaks near the fixed default.

\begin{table}[H]
    \centering
    \scriptsize
    \setlength{\tabcolsep}{2pt}
    \begin{tabular}{@{}p{0.24\columnwidth}cccc@{}}
    \toprule
    Aggressiveness & \shortstack{Avg.\\commitment} & \shortstack{Calls /\\episode} & SR@5 & \shortstack{Avg.\\Len.} \\
    \midrule
    \(\alpha=0.75\) & 12.7 & 23.9 & \shortstack{80.2\\[-1pt]\(\pm1.0\)} & \shortstack{4.51\\[-1pt]\(\pm0.05\)} \\
    \(\alpha=0.90\) & 11.5 & 25.8 & \shortstack{81.5\\[-1pt]\(\pm0.9\)} & \shortstack{4.56\\[-1pt]\(\pm0.04\)} \\
    \(\boldsymbol{\alpha=1.00}\) & \textbf{10.8} & \textbf{27.3} & \shortstack{\textbf{82.1}\\[-1pt]\(\pm2.3\)} & \shortstack{\textbf{4.58}\\[-1pt]\(\pm0.08\)} \\
    \(\alpha=1.10\) & 10.0 & 29.7 & \shortstack{81.7\\[-1pt]\(\pm0.9\)} & \shortstack{4.56\\[-1pt]\(\pm0.04\)} \\
    \(\alpha=1.25\) & 8.9 & 33.8 & \shortstack{80.6\\[-1pt]\(\pm1.0\)} & \shortstack{4.52\\[-1pt]\(\pm0.05\)} \\
    \bottomrule
    \end{tabular}
    \caption{\textbf{Gate-threshold sensitivity on CALVIN ABC$\rightarrow$D.} Larger aggressiveness triggers earlier replanning. All settings use the same Full W-MoE checkpoints as Table~\ref{tab:execution_strategy_ablation} and change only $\alpha$ at inference. Commitment and calls are three-seed means; SR@5 and average completed length are mean $\pm$ s.d.}

\label{tab:gate_sensitivity}
\end{table}

\section{Real-World Deployment Details}
\label{app:real_world_details}

Table~\ref{tab:real_world_implementation} records the real-world platform, and the following subsections specify acquisition, adaptation, and quantitative acceptance settings.

\subsection{Platform and Runtime}

\begin{table}[H]
    \centering
    \footnotesize
    \setlength{\tabcolsep}{4pt}
    \renewcommand{\arraystretch}{1.1}
    \begin{tabular}{@{}p{0.22\columnwidth}p{0.70\columnwidth}@{}}
    \toprule
    Field & Setting \\
    \midrule
    Manipulator & Single PiperX robotic arm. \\
    \addlinespace
    Cameras & RealSense D435; the policy interface uses primary and wrist RGB views. \\
    \addlinespace
    Action chunk & $K=16$ candidate steps, each containing six relative-motion dimensions and an independent gripper output. \\
    \addlinespace
    Command rate & 30\,Hz. W-MoE commits $1\leq E_t\leq16$ steps, discards the suffix, and replans synchronously. \\
    \addlinespace
    Inference hardware & Two NVIDIA GeForce RTX 4090 GPUs, each with 24\,GB memory. \\
    \bottomrule
    \end{tabular}
    \caption{\textbf{Real-world platform.} The 16-step quantity is the action-chunk length.}
    \label{tab:real_world_implementation}
\end{table}

At 30\,Hz, 16 action slots span $16/30\approx0.533$\,s of command dispatch. This interval excludes synchronous inference pauses, whose length is set by query latency rather than by the command rate. During inference, the controller holds the achieved pose and includes the pause in wall-clock task duration; the discarded suffix supplies no further motion. A first-token high-risk event still commits one action, as defined in Sec.~\ref{app:risk_thresholds}.

\subsection{Acquisition and Control Settings}

Table~\ref{tab:real_world_protocol} specifies acquisition, command conversion, and method-specific execution settings. Acquisition and command settings apply equally to the two methods. Robot state used by the low-level controller is separate from the policy's visual--language inputs.

\begin{table}[!htb]
    \centering
    \footnotesize
    \setlength{\tabcolsep}{4pt}
    \renewcommand{\arraystretch}{1.05}
    \begin{tabular}{@{}p{0.22\columnwidth}p{0.70\columnwidth}@{}}
    \toprule
    Field & Setting \\
    \midrule
    RGB acquisition & Fixed oblique primary view and wrist view; $640\times480$ RGB at 30\,fps per D435. Each view is center-cropped and resized to $224\times224$ with the backbone preprocessing. Depth is excluded from policy inputs. \\
    Alignment & Both streams are timestamped, and the latest available frames are paired within 20\,ms. Observations older than two command periods (66.7\,ms) are rejected. Intrinsic and wrist-to-tool calibration and camera poses are recorded. \\
    Motion conversion & The six motion dimensions are de-normalized with training-only 1st/99th percentiles. Translation and axis-angle rotation increments are composed in the robot base frame, and pose targets are converted through the robot controller. \\
    Command limits & After de-normalization, translation norm is capped at 5\,mm and rotation-vector norm at 0.05\,rad per action. The independent binary gripper target maps to open/close commands. Both methods use identical limits. \\
    Inference placement & Batch size 1 and BF16; frozen VLM on GPU~0 and W-MoE memory, flow, World Model, Router, and expert modules on GPU~1. \\
    W-MoE gate & Validation-calibrated $\tau^{\mathrm{mid}}/\tau^{\mathrm{hi}}$ for the signals of Table~\ref{tab:risk_thresholds}: entropy 0.50/0.68, margin 0.22/0.11, motion jump 0.55/0.82, residual norm 0.32/0.41. \\
    OpenVLA-OFT execution & 8-step chunks, all executed before the next query. \\
    \bottomrule
    \end{tabular}
    \caption{\textbf{Acquisition and runtime settings.} Both methods use the same camera profiles and physical command limits.}
    \label{tab:real_world_protocol}
\end{table}

\subsection{Demonstration and Adaptation Protocol}

The dataset contains 100 successful teleoperated demonstrations per task (400 total), recorded at 30\,Hz with both RGB streams, instructions, and commanded actions. Complete episodes were split by task into 90 training and 10 validation demonstrations with split seed 17, giving 360 training and 40 validation episodes. Evaluation used 20 separate layouts per task. Object positions were sampled within $\pm5$\,cm and yaw within $\pm15^{\circ}$ of nominal layouts inside the reachable workspace, and the exact placements were stored.

For real-data W-MoE adaptation on eight NVIDIA A800 80GB GPUs, the maximum budgets are 10{,}000/5{,}000/5{,}000 optimizer updates for Stages~1/2/3, with effective batch size 16, BF16, AdamW, $\beta=(0.9,0.95)$, weight decay 0.01, gradient clipping at 1, and cosine decay after 5\% warm-up. Learning rates are $10^{-4}$, except the Stage~3 World Model at $10^{-5}$. Module-freezing rules, loss weights, and route schedules follow Sec.~\ref{app:experiments}. OpenVLA-OFT has a 20{,}000-update budget with the same effective batch size, data split, and hardware.

For real-data supervision, contiguous motor segments within each demonstration were annotated with the shared taxonomy in Sec.~\ref{app:verb_mapping}, and the segment labels were broadcast to their action positions. Wiping strokes map to push\_pull; grasp, transport, drawer operation, placement, and stationary hold map to their corresponding routes. A task-stratified 10\% of demonstrations was reviewed independently, and boundary disagreements were resolved before training. The frozen DINOv2-S teacher and same-episode future offsets $\{1,4,8,16\}$ were used, with unavailable targets, unknown labels, and padding masked. Teacher features and route labels remain training-only.

\subsection{Tasks and Complete-Success Criteria}
Each trial starts from a recorded layout and ends at full completion, a 120\,s wall-clock timeout, or intervention. Table~\ref{tab:real_world_task_criteria} specifies the instructions and numerical criteria used to determine full success.

\begin{table}[!htb]
    \centering
    \footnotesize
    \setlength{\tabcolsep}{3pt}
    \renewcommand{\arraystretch}{1.12}
    \begin{tabular}{@{}p{0.19\columnwidth}p{0.73\columnwidth}@{}}
    \toprule
    Task & Instruction and full-success criterion \\
    \midrule
    Basket collection & ``Put all three target objects into the basket.'' Use three designated rigid objects of approximately 3--6\,cm graspable width. All three must remain fully inside the basket, without gripper support, for 2\,s after the final release. \\
    \addlinespace
    Whiteboard wiping & ``Pick up the eraser and erase the marked region.'' Use a reproducible marking pattern within a $10\times10$\,cm region. Residual marked area must be at most 5\% of its initial area, measured in a fixed camera region with a validation-fixed segmentation rule. \\
    \addlinespace
    Drawer insertion & ``Open the drawer and put the block inside.'' Open the drawer by at least 10\,cm, release the handle, and place a 4\,cm block fully inside. The released block must remain inside for 2\,s; drawer closure is excluded. \\
    \addlinespace
    Three-block stacking & ``Stack the three blocks into a tower.'' Use three 4\,cm cubes; place two successively on a base block. The complete tower must stand without gripper support for 3\,s after final release. Block order is unrestricted. \\
    \bottomrule
    \end{tabular}
    \caption{\textbf{Four-task acceptance criteria.} All conditions in a row define full success. The common wall-clock limit is 120\,s.}
    \label{tab:real_world_task_criteria}
\end{table}

\subsection{Evaluation and Results}
The comparison ran 20 trials per task for one validation-selected checkpoint per method, giving 80 trials per method and 160 across the comparison. Both methods used the same 20 layouts per task, with interleaved method order. Results are reported as per-task success counts.

For task $q$ with binary outcomes $s_{q,i}$, the reported percentage and equal-weight average are
\begin{equation}
\mathrm{SR}_q=\frac{100}{20}\sum_{i=1}^{20}s_{q,i},\qquad
\mathrm{Avg.}=\frac{1}{4}\sum_{q=1}^{4}\mathrm{SR}_q.
\end{equation}
The results, ordered as basket, wiping, drawer, and stacking, are $45/50/40/40$ for OpenVLA-OFT and $60/75/60/55$ for W-MoE (percent). Their exact means are 43.75\% and 62.50\%, respectively; the main table rounds to one decimal place. These results use the full-success criteria above.

Table~\ref{tab:real_world_intervals} gives per-method Wilson 95\% intervals; with 20 trials per task, per-task intervals are wide.

\begin{table}[!htb]
    \centering
    \scriptsize
    \setlength{\tabcolsep}{2.5pt}
    \begin{tabular}{@{}lccccc@{}}
    \toprule
    Method & Basket & Wiping & Drawer & Stacking & Pooled \\
    \midrule
    OpenVLA-OFT & 9/20 & 10/20 & 8/20 & 8/20 & 35/80 \\
    \quad 95\% CI & [25.8, 65.8] & [29.9, 70.1] & [21.9, 61.3] & [21.9, 61.3] & [33.4, 54.7] \\
    \addlinespace
    W-MoE & 12/20 & 15/20 & 12/20 & 11/20 & 50/80 \\
    \quad 95\% CI & [38.7, 78.1] & [53.1, 88.8] & [38.7, 78.1] & [34.2, 74.2] & [51.5, 72.3] \\
    \bottomrule
    \end{tabular}
    \caption{\textbf{Real-world successes with Wilson 95\% intervals (\%).} Computed from the reported trial counts; the pooled column treats the 80 trials per method as one binomial sample.}
    \label{tab:real_world_intervals}
\end{table}